\documentclass[12pt]{article}

\usepackage{newtxtext,newtxmath}
\usepackage{graphicx}
\usepackage[inkscapelatex=false]{svg}
\usepackage[letterpaper,margin=1in]{geometry}

\renewenvironment{abstract}
	{\quotation}
	{\endquotation}

\date{}

\makeatletter
\renewcommand{\fnum@figure}{\textbf{Figure \thefigure}}
\renewcommand{\fnum@table}{\textbf{Table \thetable}}
\makeatother

\usepackage{scicite}
\usepackage{url}

\usepackage{tikz}
\usepackage{hyperref}
\usepackage{xspace} %
\usepackage{xcolor} %
\usepackage[font=footnotesize]{caption}   %
\usepackage{mdframed} %
\usepackage{lineno}

\usepackage{names} %

\def\scititle{
    An Interactive Self-driving Laboratory for Robot Component Discovery: Fingertip Design as a Case Study
}
\title{\bfseries \boldmath \scititle}

\author{
	Johannes~Ringwald$^{1,2}$ and
	Sami~Haddadin$^{3\ast}$\and %
	\small$^{1}$Chair of Robotics and Systems Intelligence, 
    Technical University Munich (TUM), Munich, Germany.\and
    \small$^{2}$Munich Institute of Robotics and Machine Intelligence, TUM, Munich, Germany.\and
	\small$^{3}$Mohamed bin Zayed University of Artificial Intelligence (MBZUAI), Abu Dhabi, United Arab Emirates.\and
    \small$^\ast$Email: sami.haddadin@mbzuai.ac.ae
}

\begin{document} 

\maketitle

\begin{abstract} \bfseries \boldmath
Robot deployment in contact-rich real-world tasks remains constrained by a slow, error-prone, and sim-to-real gap-plagued hardware design process. 
To address this challenge, we introduce \DesignParadigmName (\DesignParadigmAbbrev) as an interactive expert-centered paradigm for robot and engineering embodiment discovery, combining human expertise with AI design assistance and experiment outcome-based feedback for \textit{exogenous} physical evolutionary optimization.
\DesignParadigmAbbrev extends the \emph{self-driving laboratory} paradigm from automated scientific experimentation to expert-centered engineering embodiment discovery, merging continuous human creative guidance with computational scalability, while tunneling the sim-to-real gap through task-grounded real-world synthesis and fitness feedback, leveraging the concept of \DesignPrincipleName (\DesignPrincipleAbbrev).
As an instantiation of \DesignParadigmAbbrev, we introduce \TestbedAbbrev, to our knowledge, the first domain-specific \emph{self-driving engineering laboratory} that realizes \textit{exogenous} \DesignPrincipleAbbrev as its operational principle to automate physical synthesis, testing, and evolutionary optimization of robot fingertips for deformable object manipulation, within human-guided \DesignPrincipleAbbrev cycles.
The system accelerates fingertip discovery by evaluating candidates directly in the task environment, and identifies designs for contact-rich soft-material tasks within automated, human-defined optimization runs.
This addresses a manipulation regime that remains challenging for robot-design pipelines relying on simulation or predefined fingertips.
Within \TestbedAbbrev, \emph{exogenous} \DesignPrincipleAbbrev discovers novel fingertips that enable a robot arm to accurately press unknown spring-loaded buttons with 3 mm travel depth. 
The resulting designs allow for firm one-arm or bimanual pulling of unknown materials, including strings with up to 50 N and six of the seven tested fabrics with up to 52 N, without observed slipping or material damage.
Adopting \DesignParadigmAbbrev points to a shift in how robot design and synthesis can be performed at scale.
A complementary modeling analysis suggests a design \& synthesis acceleration potential of $\approx 150\times$ for a \DesignParadigmAbbrev system with 10 AI design assistants operating at 10$\times$ human design speed.
\end{abstract}

\section{Introduction}\label{sec-intro}
To date, despite the rapidly increasing presence of robots in research and real-life applications, the development cycle for novel robotic systems to reach product reality typically spans a decade.
Such a long timescale hinders and constrains the exploration of alternative embodiments and the co-dependent development and integration of advanced intelligence \cite{wu2025autonomy}. 
The problem is particularly visible in humanoid and manipulation research, where substantial research and development efforts have advanced locomotion, perception, reasoning, and AI-based autonomy, yet reliable dexterous manipulation remains a central bottleneck for real-world deployment \cite{gu2025humanoid, welte2025interactive}.
A central part of this bottleneck is physical embodiment. In nature, morphology adapts under environmental selection pressure, enabling rapid functional specialization. 
Most robot embodiments, in contrast, remain constrained to fixed, manually designed structures rather than evolving optimized physical forms for real-world tasks despite advances in AI.
Their task performance, therefore, depends not only on control and learning but also on the hardware realization through which these capabilities are realized.
Addressing this limitation requires methods that accelerate embodiment design and control synthesis while continuously involving human experts, whose creativity, intuition, and accumulated knowledge remain essential for exploring computationally intractable design spaces.

Recent advances in AI, including scalable sequence modeling \cite{Vaswani2017_AttentionAllYou}, large language models \cite{Brown2020_LanguageModelsAre}, vision-language models \cite{Radford2021_LearningTransferableVisual}, and robot foundation models \cite{Brohan2023_RT1RoboticsTransformer}, have strengthened reasoning, perception, planning, and control capabilities in embodied systems.
This could potentially enable robot deployment in real-life applications such as service robotics or autonomous surgery that are currently out of reach.

However, the final fitness and flexibility of an operational robot system remain limited by available embodiment technology, system integration, and the physical constraints of real-world interaction.
The progression and thus the application spectrum of robots is held back by a slow and resource-intensive hardware development process. 
Design errors, human bias, as well as slow and laborious system prototyping and evaluation processes -- together with persistent limitations of virtual testing arising from the sim-to-real gap during design discovery and synthesis -- currently constrain faster design cycles.
In particular, contact scenarios remain challenging to evaluate accurately in simulation and therefore often need to be assessed a posteriori through actual physical interactions.
Robot hardware discovery resembles searching an unmapped design landscape, where task-relevant optima are progressively revealed through repeated physical synthesis, testing, and feedback.

In response to these bottlenecks, a range of design automation approaches emerged, aiming to accelerate processes from conceptual exploration to component-level optimization.
A principled categorization of these works -- depicting approaches according to their targeted \SoADesignApproach, \SoADesignComplexity, and \SoADesignEvaluation principle --  can be found in the supplementary material.
Progress unfolds mainly across several clusters:  
Simulation-based optimization pipelines have opened the door to systematic design space exploration, demonstrating the feasibility of automated search strategies for novel morphologies and mechanisms \cite{Alet2020_RoboticGripperDesign, Deimel2017_AutomatedCodesignSoft, Karrenbauer2018_OntologyBasedExpertSystem, Nguyen2018_DesignAnalysisCompliant, Pan2021_EmergentHandMorphology, Tarkian2011_MultidisciplinaryDesignOptimization, Xie2024_FinQDComputationalDesign,Cheney2014_UnshacklingEvolutionEvolving, Chocron1997_EvolutionaryAlgorithmsKinematic, Koike2022_AutomaticRobotDesign, Li2024_GeneratingFreeformEndoskeletal, Sims1994_Evolving3DMorphology, Sims1994_EvolvingVirtualCreatures, Zhao2020_RoboGrammarGraphGrammar, gu2025optimization}.
Interactive, human-centered design tools have increased transparency and usability to enable non-experts to participate in robot design tasks and to accelerate creative workflows \cite{Desai2018_AssemblyawareDesignPrintable, Pham1992_ExpertSystemSelection, Coros2013_ComputationalDesignMechanical,Geilinger2018_SkaterbotsOptimizationbasedDesign, HumphreyYang2024_AutomationSupportingHumanComputer, Mehta2014_CogenerationMechanicalElectrical, Schlagenhauf2018_InteractiveDesignControl, Schulz2017_InteractiveRobogamiEndtoend, Umetani2014_PteromysInteractiveDesign, Calin1997_DesignCooperativeMicrorobots, Dong2018_GeometricDesignOptimization}.
Recent efforts to employ generative AI for design exploration have further broadened the scope, providing first demonstrations of data-driven assistance for concept- and component-level hardware generation \cite{Gradisar2024_MachineLearnedGenerative, Hu2022_ModularRobotDesign, Shu2020_3DDesignUsing, HumphreyYang2024_AutomationSupportingHumanComputer}. 
Moreover, studies in evolutionary robotics have integrated real-world fabrication and testing into the design cycle, particularly in robot locomotion \cite{Brodbeck2015_MorphologicalEvolutionPhysical, Howard2022_GettingGripMaterio, Jelisavcic2017_RealWorldEvolutionRobot, Nygaard2021_EnvironmentalAdaptationRobot, Nygaard2020_LeggingItEvolutionary, Rosendo2017_TradeoffMorphologyControl, Vujovic2017_EvolutionaryDevelopmentalRobotics}.
Related work outside robotics advanced similar ideas, with proof-of-concept demonstrations of architectural design workflows combining computational generation, robotic assistance, and human-in-the-loop decision making into an adaptive design production process \cite{Kuma2014_IntegrativeComputationalDesign, NahmadVazquez2017_InvestigationsRoboticassistedDesign}.

Existing work often addresses individual bottlenecks in hardware development, by mitigating specific limitations or accelerating particular design stages, rather than actively reformulating how design discovery and synthesis are performed.

As a consequence, a substantial overarching research gap remains.  
Current approaches often face difficulties scaling beyond low-complexity design spaces and simplified models, potentially limiting real-world applicability.
Notably, the sim-to-real gap remains a key barrier for these design approaches, comprising two difficult-to-overcome problems, namely achieving accurate modeling and simulating the hypothetical target system with its environmental interaction.
A realistic and computationally efficient simulation of complex scenarios such as contact-based robot manipulation -- beyond simple rigid system representations -- is far from being well understood and not yet generally available for the contact-rich deformable interactions considered here. This limits the accuracy and applicability of simulation-based evaluation for design automation and acceleration. 
In essence, the sim-to-real gap remains a central limitation for accelerating -- especially contact-rich -- robot hardware design.

\begin{figure*}[!t]
\centering
\includegraphics[width=1.0\textwidth]{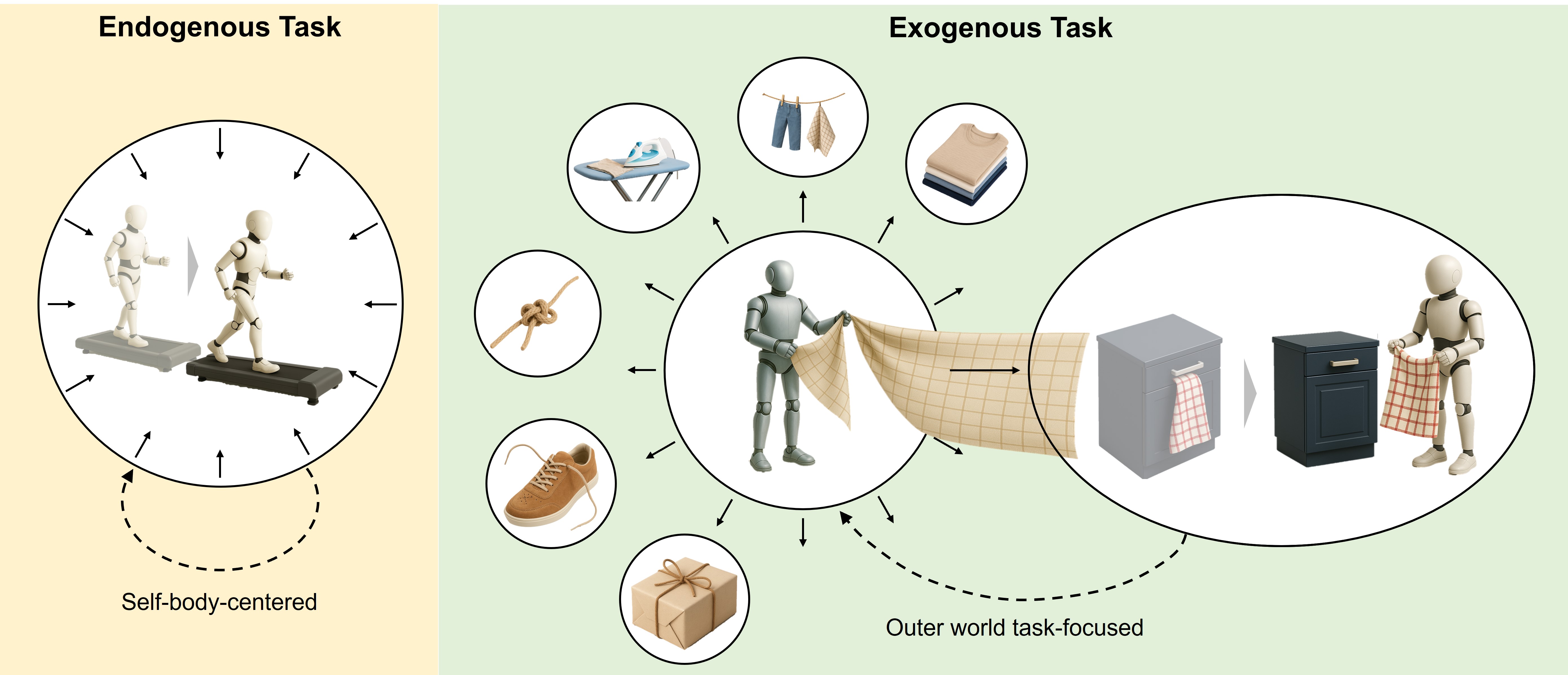}
\caption{
Difference between \textit{endogenous} (self-body-centered) and \textit{exogenous} (external-world task-focused) tasks in \DesignPrincipleName. \textit{Endogenous} tasks focus on body-centered transitions that enhance the robot’s own physical performance, whereas \textit{exogenous} tasks drive object-centered transformations of the external world to achieve desired real-world task outcomes.}
\label{fig-endo-exo-evolution}
\end{figure*}

Physical evaluation -- required to overcome these limitations -- is mostly detached from the design loop, with automatic physical testing rarely integrated as a continuous feedback mechanism. 
Isolated works in robot locomotion use physical evolutionary experiments integrating physical fabrication and testing to optimize intrinsic robot properties such as leg geometry or passive-active module architecture \cite{Vujovic2017_EvolutionaryDevelopmentalRobotics, Brodbeck2015_MorphologicalEvolutionPhysical}. 
While these studies demonstrate the feasibility of closing the loop between fabrication and physical fitness evaluation, they primarily focus on intrinsically motivated \textit{endogenous} design adaptation processes. They aim at controlling the robot’s internal state or morphology to enhance its self-performance, not achieving desired changes in the external world beyond the robot’s own body (see Fig. \ref{fig-endo-exo-evolution}),
which is key to robotics' grand challenge \emph{dexterous manipulation}.
Consequently, the \DesignPrincipleName (\DesignPrincipleAbbrev) approach \cite{Preen2014_EvolutionVerticalaxisWind} applied in these studies remains constrained to simplified, self-centered \textit{endogenous} objectives and the robot’s internal dynamics. 
Such approaches are therefore typically not directed toward discovering designs capable of acting beyond the robot itself in real-world task environments. 
Extending \DesignPrincipleAbbrev to environment-impacting, complex, and interaction-driven objectives requires a shift from \emph{endogenous} to \emph{exogenous} discovery.
We introduce \textit{Exogenous} \DesignPrincipleName that is anchored in the desired transformation of the external world -- the task itself -- instead of being confined to the robot body. 
The resulting task-centered evolution marks a paradigm shift, guided by \textit{exogenous} goals and performance that steer design discovery toward deployable, real-world functionality.

\begin{figure*}[!h]
\centering
\includegraphics[width=0.87\textwidth]{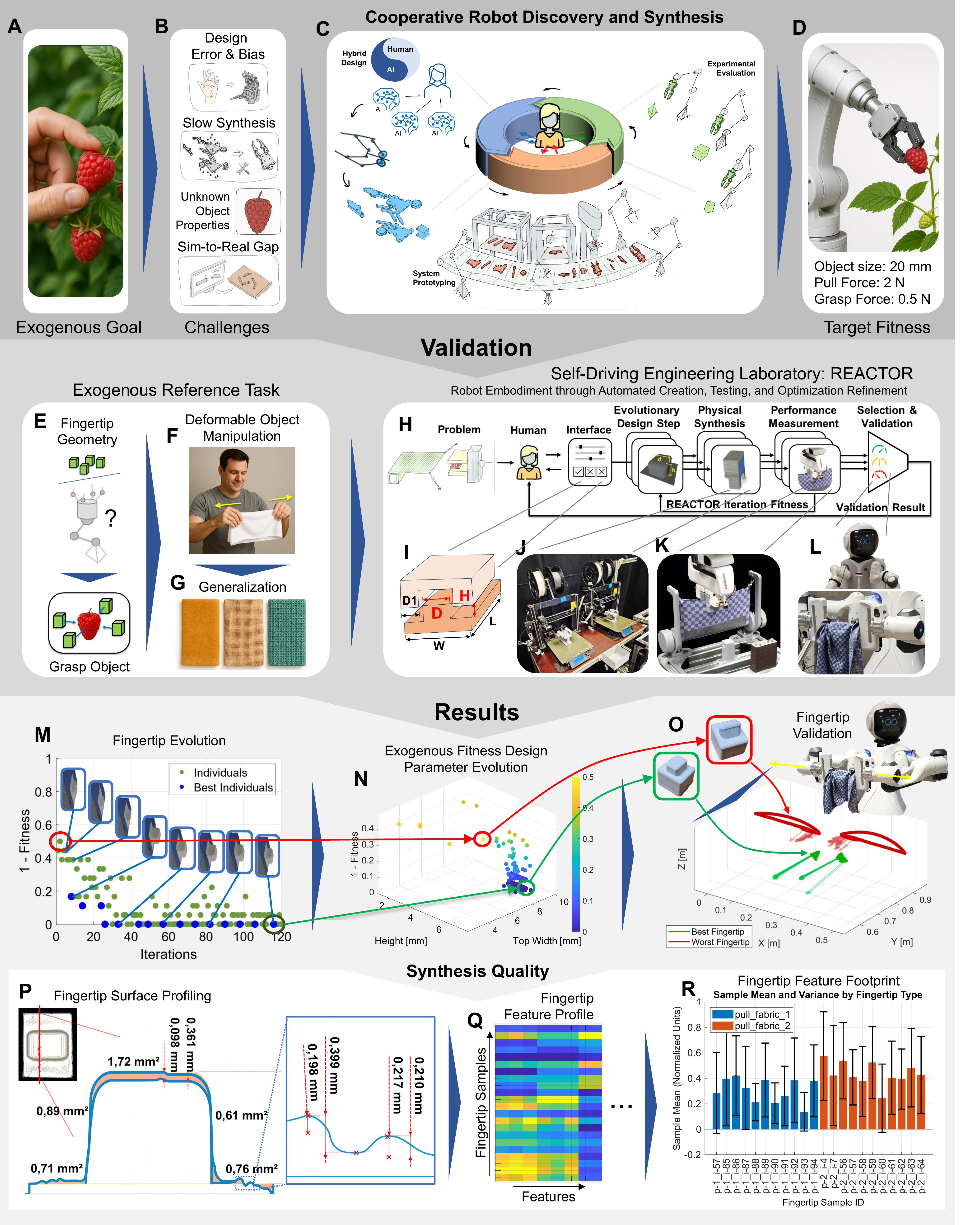}
\caption{
To address common design goals, errors, and problems (A-B), the \DesignParadigmName (\DesignParadigmAbbrev) principle (C) enables accelerated robot component design to achieve desired fitness (D).
We validate this principle on fingertip design for deformable manipulation (E-G) using the \emph{self-driving engineering laboratory} \TestbedAbbrev (H-L).
It enables iterative design, automated synthesis, and experiment-based testing and fitness measurement. 
Results demonstrate accelerated fingertip geometry discovery (M-N), successful result transfer to real-world application fabric manipulation (O), and consistent synthesis quality assessed through profiling and feature analysis (P-R).
}
\label{fig-main}
\end{figure*}

The methods that involve human expertise, generative models, or \emph{experiment feedback in the loop} processes remain largely separate proof-of-concept approaches and lack the integration and scalability required for system-level design automation.
This fragmentation leaves the potential intersection largely underexplored: Approaches that integrate \SoADesignApprHybrid human-AI design with \emph{experiment feedback in the loop} evaluation while scaling toward higher \SoADesignComplexity remain scarce.

This gap represents the lack of demonstrated systems capable of unifying computational exploration, human expertise, and real-world physical feedback to address reality-level system- and component-level challenges. 
So far, we are not aware of a demonstrated approach -- either in robotics or in loosely related architectural design workflows such as those of Kuma et al. \cite{Kuma2014_IntegrativeComputationalDesign} and Nahmad Vazquez et al. \cite{NahmadVazquez2017_InvestigationsRoboticassistedDesign}, which focus on online adaptation in general production processes -- that supports hybrid, iterative target design optimization driven by task-level fitness metrics together with automated real-world synthesis and feedback.

This missing integration closely parallels the core promise of \emph{self-driving laboratories}, which have been developed to accelerate scientific discovery through closed-loop experimentation under expert-defined objectives 
\cite{Abolhasani2023_RiseSelfdrivingLabs,
     Adesiji2026_BenchmarkingSelfdrivingLabs,
     Brazil2026_SelfdrivingLabRevolution,
     Burger2020_MobileRoboticChemist,
     Canty2025_ScienceAccelerationAccessibility,
     Cooper2025_AcceleratingDiscoveryNaturala,
     Doloi2025_DemocratizingSelfdrivingLabs,
     Shields2021_BayesianReactionOptimization,
     Tom2024_SelfDrivingLaboratoriesChemistry,
     Volk2024_PerformanceMetricsUnleash}.
Here, however, the goal is not merely to generate scientific measurements, but to discover task-performing physical embodiments for robotics and engineering through iterative real-world synthesis and evaluation.

To address these design challenges and advance component-level robot design automation while outlining a path toward system-level design, we introduce \DesignParadigmName, an interactive expert-centered extension of the \emph{self-driving laboratory} \emph{(SDL)} paradigm for robot and engineering embodiment discovery. \DesignParadigmAbbrev integrates human expertise, AI design assistance, and \textit{Exogenous} \DesignPrincipleName (\DesignPrincipleAbbrev) as the task-grounded physical search principle through which evolutionary algorithms are directly coupled with experimental synthesis and fitness feedback in one integrated design loop (Fig. \ref{fig-main} A-D).
\textit{Exogenous} \DesignPrincipleAbbrev provides a framework for evolving robots toward real-world-grounded, task-adapted embodiments, analogous to rapid morphological adaptation under high selection pressure observed in nature \cite{campbell2021ivory,cook1986postindustrial,cook1999melanic,benning2023rapid,franks2007rapid,campbell2017winter,donihue2018hurricane}. Achieving such fast adaptation requires a certain level of scalability -- the capacity to generate and evaluate large numbers of physical candidates in parallel.
Within the \DesignParadigmAbbrev design loop, the AI design assistant generates and evaluates design options with computational speed, parallelization, precision, and memory, while the human expert provides devoted intent and creativity. 
Automated synthesis with physical fitness testing ensures direct experiment feedback from reality. 
Together, these elements form a scalable \emph{Exogenous} \DesignPrincipleAbbrev system that tunnels the sim-to-real gap for design automation and 
supports faster, more transferable hardware discovery than purely simulation-based or manually driven workflows.
\begin{figure*}[!t]
\centering
\includegraphics[width=1.0\textwidth]{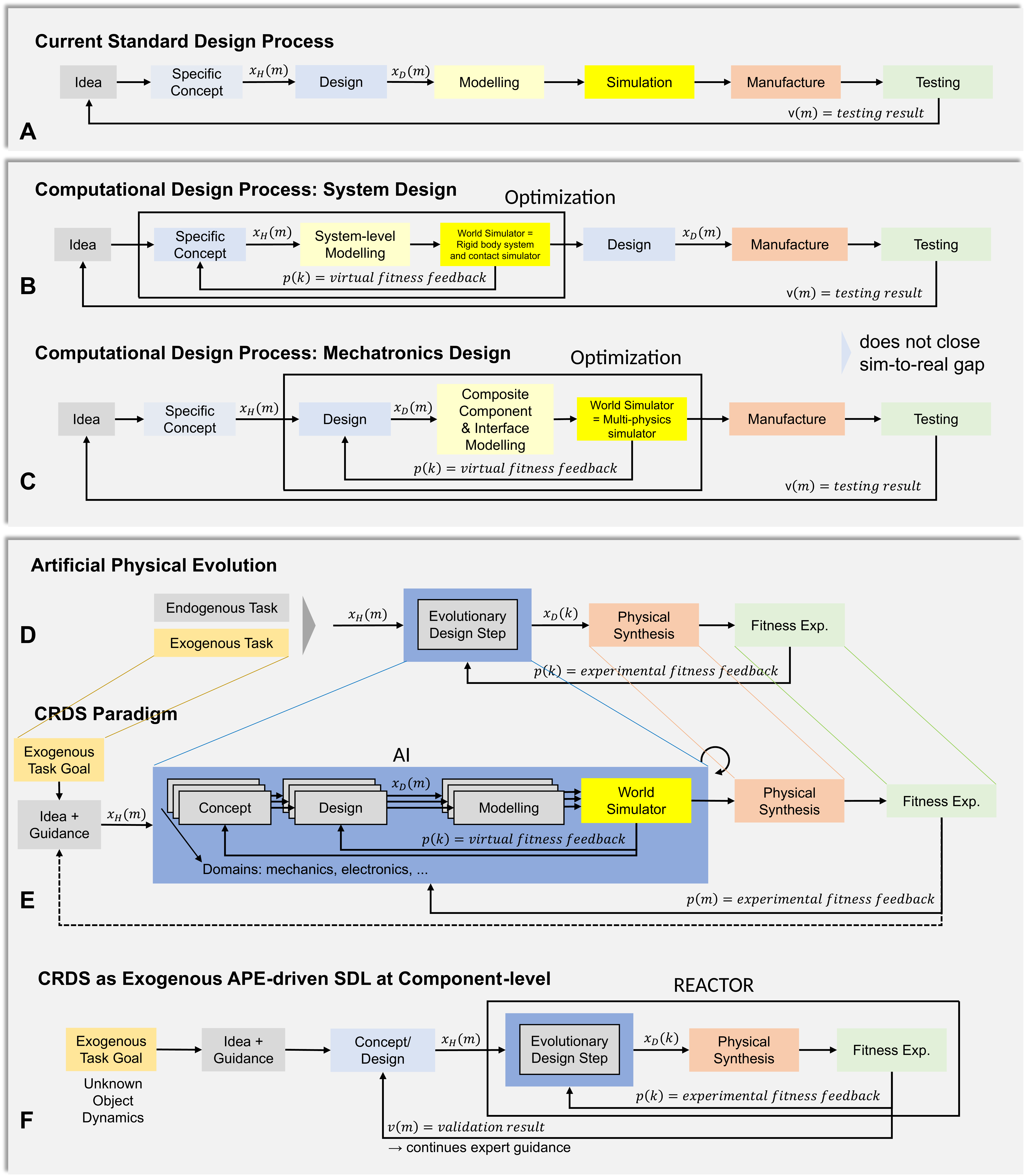}
\caption{
Comparison of conventional (A) and computational (B/C) design with the \DesignPrincipleAbbrev Principle (D), the general \DesignParadigmAbbrev paradigm (E), and the \TestbedAbbrev fingertip design (F).
}\label{fig-design-process-BDG}
\end{figure*}

Our domain-specific \emph{self-driving engineering laboratory}, \TestbedAbbrev\ (\TestbedName), provides a first concrete instantiation and experimental validation of this paradigm in practice, with \textit{Exogenous} \DesignPrincipleAbbrev\ serving as its task-grounded operational principle (see Fig. \ref{fig-main} E--L).

Figure \ref{fig-design-process-BDG} A-C depicts the overall design process of traditional and computationally assisted workflows, where the real-world manufacturing and testing results of design instances feed back into the initial ideation step instead of the current design iterations. 
However, integrating simulation-based prediction for design optimization to explore candidate solutions and increase system fitness while reducing prototyping costs cannot, by itself, close the sim-to-real gap.
As of today, not even the accurate modeling of deformable material contact interactions is fully understood, and therefore, simulations inadequately predict reality. 
Consequently, designs that perform well in simulation often fail when deployed in contact- and interaction-rich real-world tasks.
In contrast to these approaches, \DesignParadigmAbbrev formulates embodiment discovery as an interactive, expert-centered \emph{self-driving laboratory} process that integrates an \textit{exogenous}, human-guided form of \DesignPrincipleName as its search principle, embedding real-world design synthesis, physical fitness testing, and experimental feedback directly into the design iteration process.
This differentiates \DesignParadigmAbbrev from the \emph{endogenous} \DesignPrincipleAbbrev approaches discussed above, which have largely remained confined to basic, template-model-like adaptation processes with limited scalability toward real-world task-level robot design.
Essentially, this paradigm bypasses the described simulation limitations through physical design evaluation and continuous generation of experimental data for subsequent model identification and training, see Fig. \ref{fig-design-process-BDG} D-F.

Such a substantial design approach change constitutes an ambitious hypothesis, which we chose to validate by addressing important aspects of the dexterous robot manipulation problem. 
While different robot hand and end-effector morphologies and design approaches are under continuous development, their manipulation performance remains far from human-level capabilities 
\cite{Borst_DLRHandII, Bridgwater_Robonant2Hand, Friedl2015_FRCEFNewFriction, Jacobsen1986_DesignUtahMIT, Kim2023_NovelGripperRotatable}.
In manipulation, a robot's fingertips constitute its physical tactile interface, as they establish the first point of contact in robot manipulation and transmit the true contact forces.
However, systematic fingertip design remains comparatively underdeveloped, although the problem has a strongly \textit{exogenous} character: Performance emerges only through interaction with external, often deformable, objects.
This makes fingertip discovery a challenging yet well-suited case study for a domain-specific \emph{self-driving engineering laboratory}, in which \TestbedAbbrev provides a first experimental instantiation and task-level validation of \DesignParadigmAbbrev for real-world robot embodiment discovery.
The problem is relevant across diverse application domains and industrial contexts, like manufacturing and assembly, warehouse automation and packaging, textile and food handling, or assistive robotics. 
These target applications require robots to interact robustly with a wide spectrum of potentially unknown and often deformable objects.

The hypotheses guiding the framework development are as follows:
\begin{mdframed}
\begin{description}
    \item[\textbf{H1)}] \DesignParadigmName, as an interactive, embodiment discovery-focused extension of the \emph{self-driving laboratory} paradigm that leverages real-world testing and \emph{experiment in the loop feedback}, represents a principled approach for tackling the complex robot design problem by reducing the required resources and time for high-dimensional design spaces.
    \item[\textbf{H2)}] Within such an engineering laboratory, \textit{Exogenous} \DesignPrincipleName, guided through human expertise, intuition, and reasoning, is able to tackle contact-rich robot manipulation problems that remain largely unsolved -- including robust handling of soft and deformable materials by discovering the matching fingertips for the task.
    \item[\textbf{H3)}] The \DesignParadigmAbbrev paradigm can generalize from individual components to full robotic system design, defined by the joint optimization of interacting subsystems across multiple technical domains. This extension provides a pathway to accelerated system-level hardware design, shaping integrated robotic embodiments around application-specific, real-world task objectives.
\end{description}
\end{mdframed}

We conduct an experimental validation of H1 and H2 by addressing a previously difficult-to-handle challenge, namely, fingertip discovery for soft-material handling. We also evaluate the methodology and scalability pathway underlying H3 through a novel design and synthesis model.
While our results demonstrate the principal feasibility of \textit{Exogenous} \DesignPrincipleAbbrev and mark a foundational step towards \emph{Cooperative Robot Discovery} in general, we believe they also anticipate the potential behind \DesignParadigmAbbrev to 
change how robot components, and potentially larger systems, are designed and synthesized.
\clearpage

\section{Results}\label{sec-results} 
\paragraph{REACTOR}
\begin{figure*}[!t]
\centering
\includegraphics[width=0.94\textwidth]{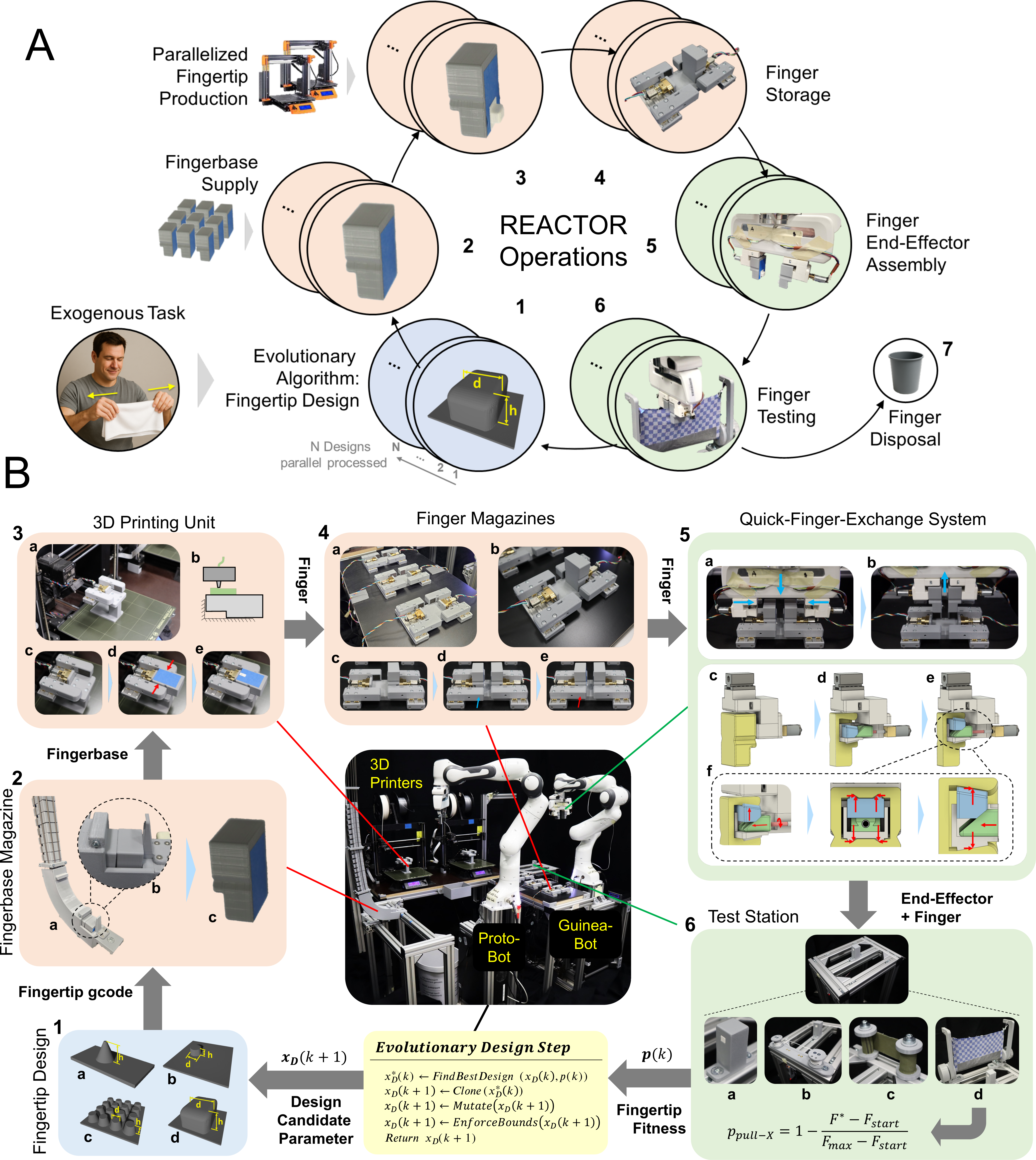}
\caption{
The \emph{self-driving engineering laboratory} \TestbedAbbrev with (A) Operations and (B) Modules producing the design candidates $x_D(k)$: (1) Fingertip design iterations a-d are transferred to the testbed process. (2)
The \ProtoBot picks a fingerbase (2c) from the fingerbase-magazine (2a/b) and inserts it into the finger-holder of the 3D-printing unit (3). This prints the fingertip design onto the fingerbase (3b). (4) The fingers are transferred to the finger magazines, which enable the \GuineaBot to load the fingers via a custom \QFEName (\QFEAbbrev) (5) and evaluate the fitness of the fingertip designs via the test-station (6a-d). The resulting fitness measurements $p(k)$ are fed back to the evolutionary optimization routine to generate the next design step $x_D(k+1)$.
}\label{fig-testbed-process}
\end{figure*}
We experimentally validated a domain-specific implementation of the \DesignParadigmAbbrev paradigm, \TestbedAbbrev\ -- \TestbedName -- as a \emph{self-driving engineering laboratory} for robot fingertip discovery (see Fig. \ref{fig-testbed-process}).
Within \TestbedAbbrev, \textit{Exogenous} \DesignPrincipleName serves as the task-grounded physical search principle that drives embodiment discovery through iterative synthesis and real-world fitness evaluation.
In this first instantiation, the computational design-assistance role is operationalized as an evolutionary optimization routine rather than a general-purpose AI design model, allowing us to isolate and validate the core closed-loop coupling of physical synthesis, task-level testing, and experiment feedback within a human-specified design template.
The system automatically designs and fabricates fingertip iterations and evaluates their fitness through autonomous experiment execution and the evaluation of grasping and manipulation ability for deformable objects (see Fig. \ref{fig-main} E-L).
This feedback continuously informs the evolutionary optimization routine about the current episode's fitness and iteratively identifies the best-performing design in the given search space for the tasks at hand, through testing in physical reality.
While this fitness denotes a design’s intrinsic capacity to fit within a given niche, the corresponding process feedback provides the observable measure, derived from real-world task interactions and outcomes.
In this context, autonomy refers to the within-trial \TestbedAbbrev loop: Candidate generation, synthesis, and fitness evaluation within the evolutionary optimization are executed automatically within a human-specified design template. Higher-level updates to the task framing, design template, parameter set, or test procedure are made between trials as human-guided \DesignParadigmAbbrev interventions.

We evaluated \TestbedAbbrev across a set of canonical soft material manipulation tasks, specifically \textit{point-contact manipulation}, \textit{tensile flexible manipulation}, and \textit{compliant surface manipulation}.
The tasks involved complex, a priori unknown mechanical responses: 
Spring-loaded \TaskPushButton to a defined depth, \TaskPullString, and two different \TaskPullFabric tasks, each aiming at establishing a firm grasped pull at maximum force. 
These tasks are challenging due to their strong sensitivity to geometry and contact-rich interactions that are difficult to predict. Their successful execution requires the combination of a suitable fingertip shape and texture with precise force control to manage nonlinear material behavior and prevent slip, slack, or tearing. In many cases, a bimanual robot setup is required to achieve the necessary pose, shape, and tension control of the deformable object.
\begin{figure*}[!t]
\centering
\includegraphics[width=1.0\textwidth]{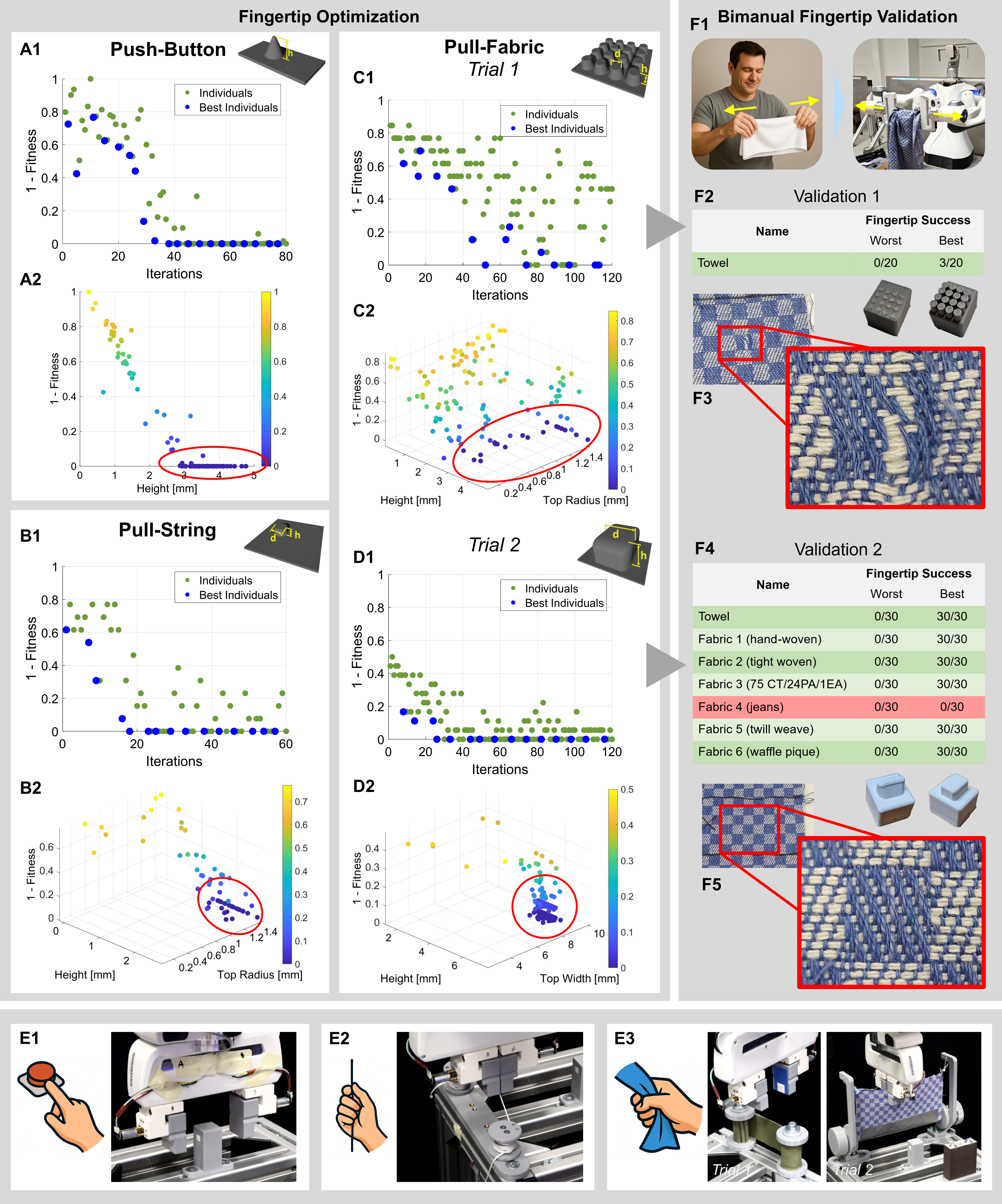}
\caption{
Evolutionary fingertip optimization fitness and design parameters for \textit{push-button} (A, E1), \textit{pull-string} (B, E2), and \textit{pull-fabric trial 1} (C, E3-left) and trial 2 (D, E3-right) scenarios - including corresponding validation results and fabric example close-up (F1-5).
Pull-fabric trial 2 follows a human-guided \DesignParadigmAbbrev design update.
}\label{fig-results-experiments}
\end{figure*}

Figure \ref{fig-results-experiments} A-D depicts the outcome across the four canonical soft-material manipulation tasks shown in Fig. \ref{fig-results-experiments} E. 
For the fitness evolution over episodes, the best-performing individuals from each generation are highlighted in blue. In the parameter-based analysis, a color scale is used to indicate the task error level associated with each design iteration point.

\textit{Exogenous} \DesignPrincipleAbbrev produced 380 fingertip iterations in 45 h (8.44 iters/h) that enabled the robot to press a 3 mm button with unknown contact dynamics, pull strings up to 50 N, and -- after two optimization trials -- firmly pull fabrics with up to 52 N. Stable high-fitness designs emerged after 20 to 40 iterations (median 30). In the transferability validation experiment to a bimanual-arm setup across seven fabrics, the final optimized fabric fingertip succeeded in 86 \% of the cases.
The optimization and validation results indicate that the \textit{Exogenous} \DesignPrincipleAbbrev-driven \TestbedAbbrev is able to converge rapidly to task-specific fingertip morphologies while also transferring optimized fingertip designs across robot target systems with different morphologies and control stacks, as well as across substantially varying material properties.

\TestbedAbbrev produced fingertip geometries that consistently achieve the required button push depth after 40 iterations, as depicted in Figure \ref{fig-results-experiments} A1/2 (push-button task). Maximum fitness is reached once the button is fully pressed to its 3 mm travel limit.
A fingertip height beyond 3 mm improves task fitness no further, which is consistent with the physical travel constraint of the button.

Figure \ref{fig-results-experiments} B1/2 (pull-string task) depicts the robot fingertip shape evolution that consistently enables high grip forces along a tensioned string. The learned morphology reflects a clear prioritization of top-surface geometry, enabling secure engagement with the string. 
Fitness convergence started after 20 iterations. A critical minimum height of 1.5 mm is required, after which the top radius becomes the dominant factor.

Figure \ref{fig-results-experiments} C1, in contrast, plots the initial pull-fabric trial showing a high degree of variability in fitness throughout the optimization process. 
Parameter analysis indicates that height is initially the dominant factor up to reaching $h = 3$ mm, after which fitness becomes top-radius dependent, but also unstable.
Subsequent experimental validation of the resulting fingertip revealed failure to accomplish the task reliably.
Based on this outcome, a second design optimization trial was conducted in which the human expert replaced the spike-like fingertip with a fabric-jamming-based design -- completing the second \DesignParadigmAbbrev cycle. For this trial, the pull-fabric test procedure is modified to provide fresh fabric samples for each trial. The fingertip design parameters within REACTOR’s optimization process were then adapted evolutionarily based on the characteristics of the new design.
Figure \ref{fig-results-experiments} D1/2 shows the improved convergence after 30 iterations with lower fitness spread and successful experimental validation.
Successful designs cluster in both height and width, indicating that a balance of these parameters is associated with successful fabric pulling in the tested setup.

To conduct these consecutive validations of the pull-fabric scenario and analyze the transferability and robustness of the optimized -- however not yet robot-integrated -- designs, we transferred the worst and final best performing fingertip design from a single stationary robot testbed with base-fixed material to a Cartesian impedance-controlled dual-arm robotic platform \cite{schneider2024scalable_platform_robot_learning}. This setup executed the task bimanually by grasping and pulling the fabric with both arms (see Fig. \ref{fig-results-experiments} F1). A test episode was considered successful if the fabric did not slip through the grippers' grip during the pulling motion.
As part of the validation, seven different fabric materials -- varying in material properties and weave structures -- were evaluated. During the initial pull-fabric trial, the final fingertip design confirmed the failure of the worst fingertip but succeeded in only 3 out of 20 validation attempts for the best design (see Fig. \ref{fig-results-experiments} F2).
We suspect that the underlying reason is fingerbase deformation during grasping, which hinders alignment between the fingertip and the counter finger.
A greater presence of 3D-printing artifacts in the fingertip design used increased the variability of the fingertip surface properties. 
In contrast, the second design iteration, where the human designer replaced the spike-like fingertip with a jamming-based design and refined the test setup and procedure, demonstrated consistent fitness (see Fig. \ref{fig-results-experiments} F4): The optimized alternative fingertip demonstrated transferability to 6/7 fabrics with a success rate of 86 \% (overall 180/210 trials). Specifically, the fingertip achieved 30/30 successful pulls with up to 52 N on a towel, hand-woven, tight-woven, 75CT/24PA/1EA blend, twill weave, and waffle piqué.
Jeans were the only exception with 0/30 successes. This is presumably due to their high bending stiffness and low-friction surface, which differ significantly from the conditions of the original towel-based fingertip optimization.
For comparison, the worst fingertip design failed on every fabric (0/210 successes).
In the first validation (Fig. \ref{fig-results-experiments} F3), the initial fingertip caused fibrous surface deformations due to fabric hooking, whereas the fingertip optimized through \textit{Exogenous} \DesignPrincipleAbbrev in the second validation (Fig. \ref{fig-results-experiments} F5) avoided such effects, enabling reliable, repeatable manipulation without damaging the material. 
The corresponding Cartesian trajectories and peak force profiles are depicted in Fig. \ref{fig-main} O.

\paragraph{\DesignParadigmAbbrev \DesignDiscoveryModel}
To understand the core properties and broader behavior of the \DesignParadigmName principle, we developed and analyzed a \DesignDiscoveryModel. The model captures key aspects such as effort requirements, convergence speed, and resulting fitness, describes the balanced interaction between human experts and computational design assistants, and provides insights into the factors shaping this interaction.
Moreover, the model enables quantification of the influence of process and infrastructure parameters -- such as the number of experimental and computational evaluation cells -- on overall design and synthesis time.
Throughout this subsection, ‘AI design assistants’ refers to modeled computational agents in the \DesignDiscoveryModel, operationalized through optimization-based search, used to analyze hybrid human–AI design-search dynamics and design-time behavior, rather than to deployed modules of \TestbedAbbrev.
\begin{figure*}[!t]
    \centering
    \includegraphics[width=1.0\textwidth]{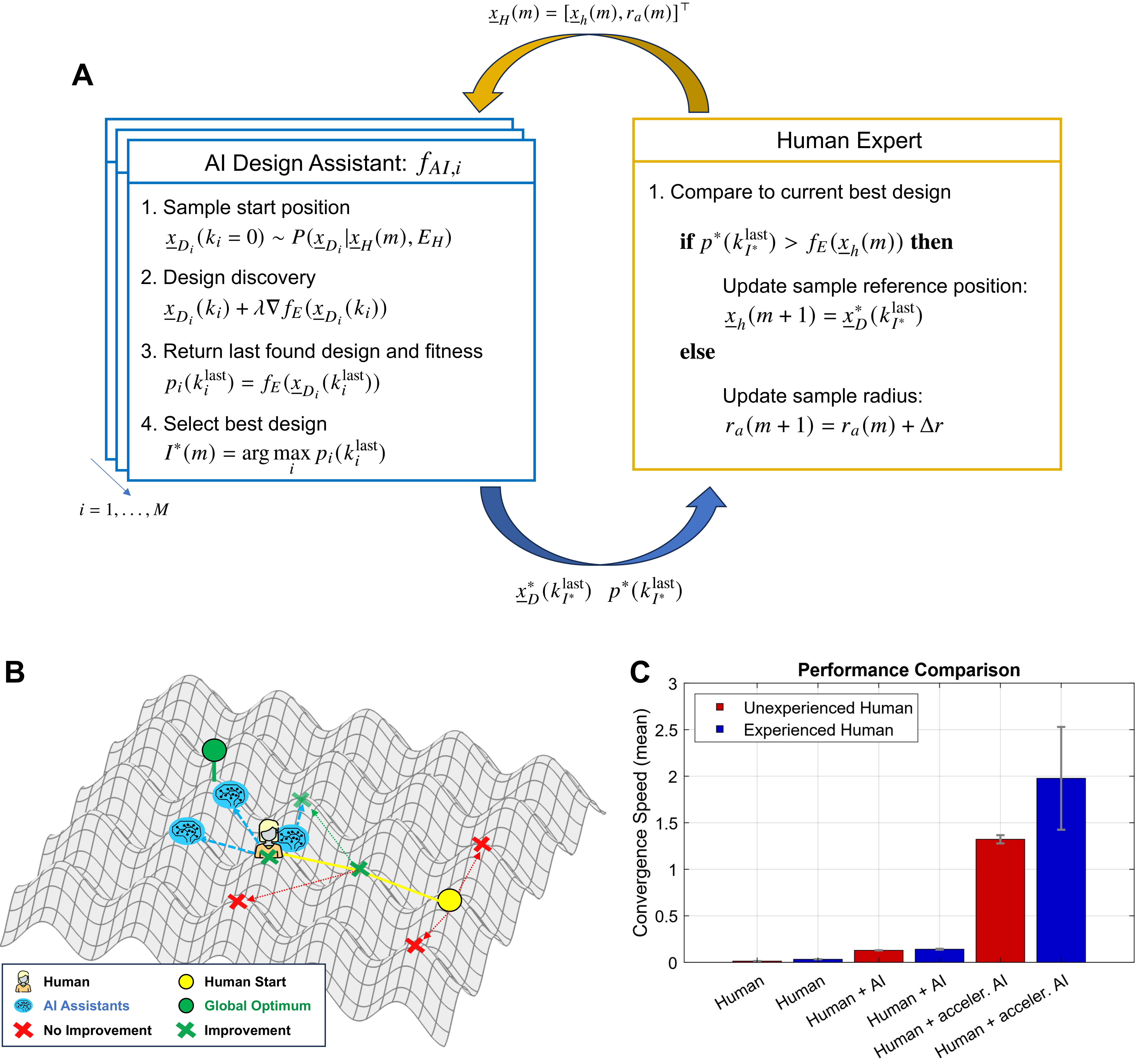}
    \caption{
    (A) \DesignDiscoveryModel process of the \emph{Hybrid Human-AI design} scenario -- illustrating how multiple AI design assistants perform local searches (discovery, synthesis, fitness measurement) in the design space and return their best candidates to the human expert, who evaluates these candidates against the current best design, updates the design state if an improvement is found, or expands the sampling radius otherwise.
    (B) \DesignDiscoveryModel simulation, showing how a human expert, cooperating with a number of AI design assistants, navigates the design landscape.
    (C) \DesignDiscoveryModel convergence speed results for three canonical systems cases: (1) human-only optimization with assumed low and high expertise level, (2) human with AI assistants, and (3) human with accelerated design assistants.
    }\label{fig-results-KDM}
\end{figure*}

The dynamics of \DesignParadigmAbbrev describing the \emph{Hybrid Human-AI design} search (see Fig. \ref{fig-results-KDM} A-B), where the AI design assistant discrete dynamics is
\begin{align}
    \underline{x}_{D_i}(k_i+1) &= 
    \begin{cases} 
        \underline{x}_{D_i}(k_i) \sim P(\underline{x}_{D_i}|\underline{x}_H(m), E_H), 
        & \text{for } k_i = 0 \\[0.5em]
        \underline{x}_{D_i}(k_i) + \lambda \nabla f_E(\underline{x}_{D_i}(k_i)), 
        & \text{if } 
        \left\| \nabla f_E(\underline{x}_{D_i}(k_i)) \right\| > \epsilon_l 
        \quad %
        \text{and} \quad k_i \leq k_{i}^{\max}
        \\[0.5em]
        \underline{x}_{D_i}(k_i^{\text{last}}), 
        & \text{otherwise.}
    \end{cases}
\end{align}
It starts each trial $m$ by sampling an initial design candidate $\underline{x}_{D_i}(0)$ from a hybrid distribution $P(\cdot)$ (Log-normal for radius, von Mises for angle), centered at the human’s current design $\underline{x}_H(m)$ and modulated by the human expertise level $E_H$. The actual discovery process of each AI design assistant $i$ is modeled as an iterative gradient-based approach with learning rate $\lambda$ until either the learning threshold $\epsilon_l$ or the maximum step count $k_i^{\max}$ is reached. Once either condition is no longer met, the assistant stops and returns its last design candidate.

The human expert dynamics is expressed as
\begin{align}
    \underline{x}_h(m+1) &= 
    \begin{cases}
        \underline{x}_D^*(k_{I^*}^\text{last}), & \text{if }  
        f_E\left(\underline{x}_D^*\left(k_{I^*}
        ^{\text{last}}\right)\right) > f_E\left(\underline{x}_h(m)\right) 
        \quad %
        \text{and}
        \quad 
        \left|f_E(\underline{x}_h(m)) - p_d \right| \geq \epsilon_H\\
        \underline{x}_h(m), & \text{otherwise.}
    \end{cases} 
\end{align}
By the end of each trial, the current best design $\underline{x}_h(m)$ is compared with the best design $I^*$ returned by any assistant, and the higher-performing design is retained. The discovery process terminates if the selected design reaches the desired design quality $p_d$.

Figure \ref{fig-results-KDM}-C depicts the average convergence speed for three canonical scenarios of the \DesignDiscoveryModel. Thirty search runs have been conducted for each scenario. 
We used the widely adopted Rastrigin benchmark function to represent the design space landscape. As described, the AI assistant design process was modeled using a gradient-based approach with a $10\times$ operation speed-up compared to a human designer. 
Human expertise and creativity were emulated by a probabilistic noise model, sampling assistant start positions around the true vector toward the global optimum.
Under these modeling assumptions, we made the following observations:
Augmenting a human designer with 10 cooperative AI assistants accelerates the design search by $10\times$ when assistants operate at human-equivalent speed, and by up to $150\times$ when using accelerated assistants -- running ten times faster than non-accelerated counterparts.
Furthermore, the hybrid approach elevates non-expert performance toward expert levels: With equal-speed assistants, it reduces the $2.5\times$ human-only gap to near parity, and with accelerated assistants, it narrows the gap to $1.5\times$ -- making outcomes far less dependent on prior experience.
These modeling results indicate that \DesignParadigmAbbrev can significantly speed up the design discovery process compared to human expert designers alone, while reducing the influence of human expertise level on the discovery speed.

Furthermore, under the assumption that design time can be approximated through basic time-series and parallelization calculations, and that design candidate evaluation can be parallelized, the \DesignDiscoveryModel indicates that the acceleration potential of \DesignParadigmAbbrev arises from three reinforcing factors: Increasing parallelism in experimental evaluation, reducing the time per design iteration, and lowering the total number of iterations by 75 \%, assuming corresponding advancements in design generation quality, synthesis and testing processes. 
Under these modeling conditions, applying these levers speeds up design by a factor of 80 -- compared to the non-parallelized and non-optimized case.
However, growing design complexity -- modeled here as an increase in fundamental design parameters $n$ -- may rapidly diminish such gains, assuming it affects the design time ${\sim}n^3$. 
Presuming that simulation-based evaluation significantly lowers the required number of design iterations, the integration of rapid, simulation-based exploration and evaluation may restore and extend fitness again, reducing design time by up to approximately eight orders of magnitude in the high-parameter regime -- compared to the base case with experimental evaluation only.
These modeling results suggest that \DesignParadigmAbbrev can maintain high design throughput for complex, high-dimensional problems, when supported by scalable infrastructure and virtual evaluation pipelines.

Detailed descriptions of the fingertip discovery experiment setup, procedure, and results, along with additional details of the Design and Synthesis model and visualizations of its scaling analysis results, are provided in the supplementary material.

\section{Discussion}\label{sec-discussion}
A domain-specific implementation of the \DesignParadigmAbbrev paradigm has been experimentally validated for robot fingertip discovery through \TestbedAbbrev\ -- \TestbedName -- as a \emph{self-driving engineering laboratory} (see Fig. \ref{fig-testbed-process}).
Specifically, the present study instantiates \DesignParadigmAbbrev in gripper fingertip design, a physical interaction bottleneck where task success depends on contact, friction, compliance, and surface geometry. Using \TestbedAbbrev, we discovered functional gripper fingertips for deformable object manipulation.
To the best of our knowledge, successful fingertip design for such deformable-object tasks has not been achieved through simulation alone. The problem appears simple at first glance, but its dependence on real contact mechanics makes it difficult in practice.
Accordingly, fingertip design for deformable object manipulation represents an appropriate case study for \DesignParadigmAbbrev: \TestbedAbbrev replaces insufficient simulation-based fingertip evaluation with physical fitness measurements, allowing the robot system to optimize its grip through direct experimentation.

The skills required to conduct these tasks were selected for their canonical nature -- similar to “pick-and-place” and “peg-in-hole” tasks -- and are highly relevant for general-purpose robot manipulation.
We cover compliant mechanisms \textit{point-contact manipulation} in the push-button task (e.g., pressing buttons or operating switches), \textit{tensile flexible manipulation} in the pull-string task (e.g., pulling cables or routing wires), and \textit{compliant surface manipulation} in the pull-fabric task (e.g., grasping or folding fabrics). 
These interaction modes occur across a vast range of practical applications but are difficult to capture in simulation due to frictional effects, large deformations, and extreme material heterogeneity, making real-world evaluation central here.

The experimental results from the pull-fabric scenarios reinforce this point: While the first validation largely failed, the second one succeeded consistently after a human-guided \DesignParadigmAbbrev update to the design template and test procedure. 
The optimization and validation experiments also provide concrete insights into how fingertip morphology and design parameters affect task performance.
The pull-fabric results, for example, indicate that, for towel-like woven fabrics, successful grasping does not rely primarily on standard approaches such as form-closure-based hooking or mechanical interlocking between fabric and fingertip. Instead, the effective fitness of the second design suggests that capstan friction-based jamming serves as a viable alternative grasping mechanism.
For example, during the fingertip evolution, fingertip heights beyond a critical level did not further improve fitness, whereas the top-width parameter remained influential. The final pull-fabric fingertip design fitness was more sensitive to a specific combination of height and top width. 
The capstan friction-based design of this fingertip evolved toward a niche well-suited for fabric pulling, making it generally more successful than the first pull-fabric design.

Taken together, these results support \textit{Exogenous} \DesignPrincipleAbbrev as the task-grounded operational principle of \TestbedAbbrev and the underlying search principle within \DesignParadigmAbbrev. This marks a paradigm shift in physical design evolution: Candidate embodiments are no longer selected according to internal, robot-centered performance metrics alone, but according to externally defined real-world interaction tasks that transform the state of the environment and the objects within it.
The transition from \textit{endogenous} to \textit{exogenous} \DesignPrincipleName allowed the evolutionary design process to operate directly on manipulation-relevant task outcomes, producing functional high-performance fingertip designs for problems for which simulation-only designs are not sufficient in this setting.

This task-grounded evolutionary loop is embedded in \DesignParadigmAbbrev, which we consider a key contribution for future robot design discovery and synthesis. Its novelty lies not only in automating individual design steps but in organizing human expertise, AI-assisted design exploration, automated synthesis, and real-world experiment feedback into one physically grounded discovery process. Within this framework, the human expert provides task framing, design intent, and continuous guidance, while AI design assistants and automated physical evaluation expand the searchable design space beyond what can be explored through manual iteration alone. This goal-oriented synthesis approach therefore combines and expands the capabilities of human experts and AI design assistants in a mutually beneficial way, helping to accelerate the slow and resource-intensive exploration of high-dimensional robot design spaces.

The integration of real-world experiment fitness feedback is the key mechanism that connects these elements and differentiates \DesignParadigmAbbrev from traditional forward simulation-only optimization.
In this sense, our results show that the \emph{self-driving laboratory} paradigm can be extended from automated scientific experimentation to robot embodiment, component, and hardware design. In this adaptation, the goal is not only to optimize a recipe, process, or material, but to discover a task-performing physical embodiment through iterative synthesis and real-world evaluation.

We tunnel the sim-to-real gap systematically through experimental fitness feedback, which otherwise consistently persists even with increasing simulation capabilities. 
This is particularly important for unknown contact regimes, where pure forward computation is constrained by what is already represented in available simulators or world models.
Current simulation can undoubtedly interpolate and recombine within a modeled regime. However, new discoveries across unknown contact regimes require real-world experiments and their feedback to address the sim-to-real gap. 
We intentionally take this physical-first approach, letting task dynamics inform the optimization loop through measured physical outcomes:  
Contact, friction, compliance, and failure modes are most reliably revealed when the robot actually interacts with real materials and mechanisms, not when we approximate them with 
incomplete and therefore possibly inaccurate simulators for such interaction modes.
\DesignParadigmAbbrev enables the generation of successful designs for contact-rich manipulation of deformable objects, where simulation-based evaluation remains limited despite major efforts.
In this context, the presented results support a complementary view of this sim-to-real problem: Progress on the sim-to-real gap can be bootstrapped by addressing the real-to-sim gap first. When relevant contact regimes are not yet known or modeled, simulation data cannot replace empirical interaction data, but depend on such data to build reliable models, simulations, and design predictions.
In this setting, the experiment is not merely a validator of candidate designs, but the primary source of knowledge acquisition for previously unknown contact regimes.
This follows the scientific method, which requires confronting proposed models with empirical observations that can falsify them, rather than evaluating them only within simulations that cannot provide independent tests \cite{Popper2014_ConjecturesRefutations}.
 
Such a view reframes \emph{self-driving laboratories} in robotics as a method for discovering physically valid embodiment design principles precisely where simulation is not yet sufficient as the sole evaluator.
Accordingly, \DesignParadigmAbbrev contributes not only automation, but a closed-loop epistemic strategy that uses accumulated experimental evidence to progressively tunnel the sim-to-real gap.
It is therefore a direct route to expose novel, high-performing designs and physical task characteristics.

In this context, \TestbedAbbrev generates high-quality, task-relevant datasets that capture the underlying dynamics of contact, deformation, and material interactions -- instrumental in training advanced AI models and refining high-fidelity physical simulations pointing the way toward future comprehensive “world models" \cite{Xing2025_CritiquesWorldModels}.
The fingertip optimization and validation results already illustrate this role: The observed morphology -- fitness relationships and capstan-friction-based grasping mechanism provide potential design-model training data that
are not readily captured by simulation alone.

Further, we believe our work is highly relevant to ongoing global debates about why current robot systems still underperform at embodied skills  -- in particular, dexterous manipulation -- despite rapid progress in AI, perception, and control \cite{Amato2025_DataSolveRobotics, Goldberg2025_EngineeringDataGap}. 
One concrete physical bottleneck is that current robot hands and fingertips still struggle to reliably and autonomously manipulate deformable objects \cite{Zhu2022_ChallengesDeformableObjects}, which may partially explain why robust dexterous manipulation remains elusive despite significant investments in humanoid platforms and “human-like grasping”.
Current systems often rely on rigid actuation and central control approaches, missing systematic, experiment-driven design of the embodiment under real contact conditions.
The decisive challenge lies in surface interactions and frictional mechanics, which remain difficult to capture with today’s simulation methods or world models, as suitable training or identification data are still scarce.
Solving these problems would have numerous applications in domains such as household and service robotics, where objects like towels, clothing, or packaging material are handled millions of times every day.  
Comparable impact may emerge in healthcare, agriculture, and industrial automation.

In this context, the presented work supports a broad and bold vision:
By tackling the challenging and highly relevant case of deformable object manipulation, we demonstrate experimental feasibility of \DesignParadigmAbbrev in a concrete robot embodiment discovery setting.
This establishes the foundation for future extensions toward a more comprehensive design framework, enabling greater design complexity across various application domains.

\begin{figure*}[!t]
\centering
\includegraphics[width=1.0\textwidth]{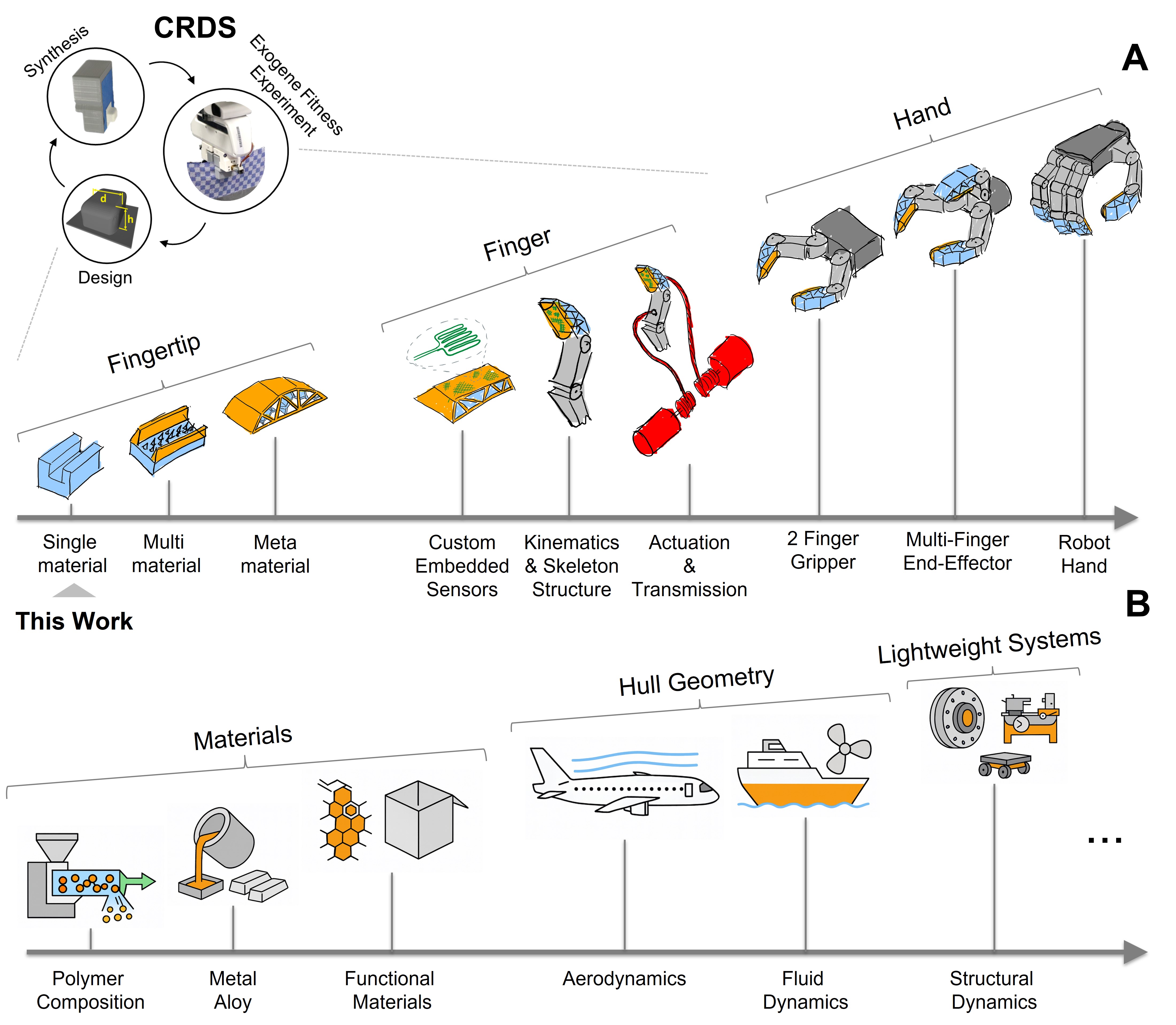}
\caption{
\DesignParadigmAbbrev roadmap A depicts a potential path from single material fingertip geometry to multi- and metamaterial fingertips with custom embedded sensor design, leading to design optimization of fully actuated finger modules, generalizable to parallel finger gripper, general multi-finger end-effectors, and finally anthropomorphic robot hands.
Roadmap B highlights the possible extension of \DesignParadigmAbbrev to other domains such as material development via polymer composition, metal alloys, or functional material design, aero- and fluid dynamics for aerospace and maritime applications, as well as structural dynamics for mobile platforms, or light-weight machining.
}
\label{fig-future-roadmap}
\end{figure*}

The current \TestbedAbbrev prototype, focused on fingertip design for deformable object manipulation, was therefore deliberately chosen as a demanding yet basic proof of concept. As described, fingertip optimization, which is generally still in its infancy, tackles one of the most challenging areas to simulate, due to compliant contact mechanics between deformable surfaces. Therefore, it is a strong case for demonstrating the value of physical experiment-based iteration. The developed setup provides a foundation to extend the paradigm toward other domains and higher levels of design complexity.
These alternative domains could enable faster iterations, simpler fabrication, and more controlled testing, following the \DesignParadigmAbbrev paradigm of continuous, human-guided design discovery with automated synthesis and evaluation.
Examples in Fig. \ref{fig-future-roadmap} B include material and chemical composition, such as polymer composition or metal alloys, as well as functional structures and composite optimization, ranging from 3D-printed honeycombs to origami-inspired packaging.
It further includes aero- and fluid-dynamic components, such as propellers, airfoils, or hydrodynamic hull sections, which can be tested in wind or water tunnels. 
Beyond these areas, structural dynamics and vibration control systems, including rotor components, mobile platforms, or lightweight machining, may be suitable to be integrated into an \DesignPrincipleAbbrev discovery cycle.

Despite this potential, the scalability of \DesignParadigmAbbrev is currently limited by the achievable design quality per iteration, prototyping and evaluation speed, the available spectrum of robot skills, and the achievable level of testing automation. 
The proposed design parametrization and representation are still domain-specific and depend on human pre-selection.
A consistent cross-domain design representation is still missing. Such a representation would be required to cover all design-relevant domains of a mechatronic system and enable holistic system evolution and optimization.
Coping with the resulting larger design complexity will benefit from advances in AI design capabilities, physical modeling and simulation, fast prototyping, as well as robot manipulation capabilities.
Furthermore, the human-AI design assistant interaction is currently missing a supporting interface that seamlessly interconnects human expert guidance, AI design, simulation-based evaluation, fast prototyping, and physical evaluation to reduce the overall design time.

To overcome these limitations and enable the transition to more complex problems (see Fig. \ref{fig-future-roadmap} A) and other domains, future work needs to focus on a real-time human design assistant interface and design framework. Such a framework will need to integrate simulation and experiment-based design feedback to streamline the human-AI interaction and improve iteration time and quality.
Realizing such an interface and design framework will require coordinated advances not only in AI and robotics, but also in human-AI interaction and human-guided learning mechanisms. This underscores the importance of broader community contributions in User Experience and Interaction, as well as Human–Robot Interaction.
To support this transition toward an integrated human–AI design framework, experimental setups for design data generation need to be implemented with gradually increasing design complexity. Similar to curriculum learning \cite{Bengio2009_CurriculumLearning}, this staged progression ``schools'' the design assistants toward increasingly sophisticated, reality-grounded design discovery models and tasks along a dedicated development roadmap (see Fig.~\ref{fig-future-roadmap}).

The first step on this pathway could be to progressively extend the presented fingertip design use-case by transitioning from single-material fingertip structures to multi-material and meta-material configurations. 
As depicted in Fig. \ref{fig-future-roadmap} A, this would address limited object adaptability and support fragile-object and multi-object manipulation with a unified fingertip design, representing an important step for service- and healthcare-related robot systems. 
This also lays the groundwork for the integration of custom-embedded sensors, finger kinematics and skeleton structures, mechanical mechanisms, or actuation and transmission aspects -- enabling the integration and synergistic arrangement of the mechatronic finger components beyond the current state of the art (see Fig. \ref{fig-future-roadmap} A). 
These highly integrated finger modules may serve as the base for increasingly sophisticated end-effector designs, transitioning from two-finger grippers toward multi-finger end-effectors, eventually enabling the development of advanced anthropomorphic robotic hands with capabilities beyond those of current systems through \DesignParadigmAbbrev (see Fig. \ref{fig-future-roadmap} A). 
This transition could gradually enhance the robot's manipulation capabilities and feasible task range -- potentially addressing challenges, including in-hand manipulation or disturbance-robust object manipulation. Such abilities may have broad implications for domains such as industrial assembly, service robotics, and healthcare. 

Notably, we believe that this roadmap could advance \DesignParadigmAbbrev not only by accelerating hardware development for complex multi-domain (sub-)systems, but also by broadening the spectrum and quality of robotic manipulation more generally.
At the same time, this roadmap scales the data-generation role demonstrated by \TestbedAbbrev from individual fingertip experiments toward continuous streams of real-world interaction data that can be used to train physical real-time models of contact, deformation, and friction. 
By grounding simulations and world models in such experimental data, their accuracy and generality may be improved, extending scalable simulation-based evaluation even for problems that remain challenging for current approaches.
These improved models will strengthen simulation-based evaluations by reducing the sim-to-real gap, moving toward a high-fidelity "design discovery world model" that links virtual design predictions with physical outcomes.

Altogether, these developments may gradually enable a principal \textit{Exogenous} \DesignPrincipleAbbrev\ design loop that, if reaching a sufficient level of capability, could potentially bridge the gap between virtual and physical system realization, enabling significantly faster and more resource-efficient design of complex multi-domain systems.
At the longest horizon, this convergence may also affect robot self-replication and artificial evolution by enhancing automatic synthesis of design candidates through advanced prototyping infrastructure and processes. In this sense, it connects to a long-standing trajectory from von Neumann’s self-reproducing automata \cite{JohnvNeumannandArthurWBurks1966_TheorySelfreproducingAutomata} and Zuse’s reflections on machine self-replication \cite{Zuse1967_UberSichSelbst}, through NASA’s studies of modular self-assembly and reproduction in space \cite{ROBERTFREITAS_SELFREPLICATINGGROWINGLUNAR,Freitas1982_AdvancedAutomationSpace}, to the automated evolution of morphology and function explored by Sims and Lipson \cite{Sims1994_EvolvingVirtualCreatures,Lipson2000_AutomaticDesignManufacture}.
Such systems will expand the spectrum of autonomous physical testing of these instantiated candidates through advanced robot manipulation skills, learned from continuous real-world experiment feedback. In addition, they will augment virtual system evaluation by enabling high-fidelity world models for virtual evolution.

\section{Materials and Methods}\label{sec-methods}
This section describes the modeling framework for the \DesignParadigmName paradigm, the \TestbedAbbrev automated synthesis and evaluation infrastructure and processes, a synthesis design quality assessment process, and the experimental protocols used for fingertip optimization and validation.
\paragraph{\DesignParadigmName}
The \DesignParadigmName model captures the overarching human-AI interaction dynamics and key influencing factors underlying \DesignParadigmAbbrev.
On this basis, we specify \textit{Exogenous} \DesignPrincipleAbbrev as the task-grounded operational principle that drives the \TestbedAbbrev experimental prototype introduced in Section \ref{sec-results} (Results).
Finally, we detail the \DesignDiscoveryModel, which is used to study the scaling characteristics of the \DesignParadigmAbbrev paradigm independently from any particular physical implementation.  
\subparagraph{The \DesignParadigmAbbrev Paradigm}
The \DesignParadigmName paradigm forms an iterative, experiment-driven process in which a human expert and AI design assistants cooperatively generate candidate designs and assess their fitness through real-world experiments to achieve the desired design quality $p_{d}$. Each trial produces new fitness measurements that directly feed back into the autonomous discovery loops and are used by the human expert to guide the AI’s subsequent design proposals. This closed feedback loop between generation, fabrication (=synthesis), and evaluation is expressed by the interaction dynamics
\begin{align}
    \underline{x}_D(m+1) &= f_{AI}\left(\underline{x}_D(m), p(m), x_H(m)\right) \\ %
    x_H(m+1) &= f_H\left(\underline{x}_D(m), \underline{p}(m)\right) \\ %
    \underline{p}(m) &= f_E\left(\underline{x}_D(m)\right), %
    \label{eq-new-design-paradigm}
\end{align}
where $\underline{x}_D(m)$ denotes the design discovery iterations generated during trial $m$ and, $\underline{p}(m)$ denotes the corresponding fitness outcome for $\underline{x}_D$, measured through the real-world experimental evaluation module $f_E$ after physical fabrication and performance testing. 
The human expert $x_H(m)$ provides input for the design process, which is derived from both the current design iteration and its observed fitness.
The function $f_{AI}(\cdot)$ represents the algorithm's next design iteration $\underline{x}_D(m+1)$ based on the previous design $\underline{x}_D(m)$, its measured fitness $\underline{p}(m)$, and the human input $x_H(m)$. The function $f_H(\cdot)$ is the human expert update process, integrating the latest design and fitness data to influence future search directions. 
\subparagraph{\DesignPrincipleName Model}
The \TestbedAbbrev system prototype implements the fingertip design and synthesis according to the \textit{Exogenous} \DesignPrincipleName model, as the task-grounded operational principle underlying the laboratory realization used in this work. It follows the \DesignParadigmAbbrev-principle, where fitness evaluation and process feedback are directly derived from externally induced, real-world task interactions.
Its underlying design process dynamics are
\begin{align}
    \underline{x}_D(k) &= [ x_{d_1}(k), ..., x_{d_c}(k), ... , x_{d_N}(k)]^\top\\
    \underline{x}_D(k+1) &= f_{evo}(\underline{x}_D(k), \underline{p}(k), x_H(m)) \\
    \underline{p}(k) &= [ p_1(k), ... , p_c(k), ... , p_N(k)]^\top\\
    p_c(k) &= f_E\!\left( \underline{x}_D(k) \right) = f_{\text{test}}\!\left( f_{\text{synth}_j}\!\left( x_{d_c}(k) \right) \right) \\
    x_H(m+1) &= f_H \!\left( f_v\!\left( x_{d}^*(k) \right) \right),
\end{align}
forming a multi-rate system, where $m$ indexes the outer design loop of human-guided trials and $k$ the inner design loop of the evolutionary optimization generations executed by REACTOR within a single trial. For each trial $m$, a complete optimization run over $k=1 \dots k_{\max}$ is performed, starting from an initial design configuration and concluding with the best performing physical candidate for that trial. $\underline{x}_D(k)$ denotes the vector of fingertip design candidates $x_{d_c}(k)$ for a population size $N$ and $\underline{p}(k)$ its measured task fitness. $\underline{p}(k)$ is obtained through $f_E(\cdot)$, which combines parallel physical synthesis $f_{\text{synth}_j}(\cdot)$ across all $M$ design prototyping machines -- indexed by $j$ -- with autonomous performance testing procedure $f_{\text{test}}(\cdot)$. 
The achieved task fitness is expressed by the physical task error $\underline{e} = p_d - \underline{p}(k)$, indicating the discrepancy between the achieved and the desired task fitness on \textit{exogenous} goal metrics. Example tasks are pushing a button to the desired displacement or maximum achievable pull force without slippage.
The update of $\underline{x}_D(k)$ to $\underline{x}_D(k+1)$ is conducted through an evolutionary design optimization step $f_{evo}(\cdot)$, which generates a new design iteration based on the current designs $\underline{x}_D(k)$, their measured fitness $\underline{p}(k)$, and the human expert’s input $x_H(m)$ for the current trial $m$. 
After a set of optimization steps, the best-performing design $x_{d}^*(k)$ from trial $m$ is validated on the experiment robot setup $f_v(\cdot)$. 
The outcome of this validation is then used by the human expert to update its own state $x_H(m+1)$. 
In the \DesignParadigmAbbrev context, this involves selecting the scenario-specific parametrized fingertip design. This choice defines the specific fingertip parameters to be optimized within the design space for the next trial’s optimization run, such as fingertip height or top radius, along with their allowed ranges.

\subparagraph{\DesignDiscoveryModel}
The \DesignDiscoveryModel formalizes the human and AI design assistant dynamics $f_H$ and $f_{AI}$, respectively. It allows comparison between cooperative human–AI design discovery and traditional \SoADesignApprHumanOnly design approaches.
Its objective is to quantify how core parameters -- such as human expertise level, or the number and speed of AI design assistants -- influence the discovery process. In particular, it examines the resulting discovery speed, convergence behavior, and resulting design fitness when modeling the search toward the desired \textit{exogenous} design quality $p_d$.
Two principal modeling scenarios are considered: \emph{Hybrid Human-AI design} and \emph{Human-only design}.

The AI design assistant model represents the \DesignPrincipleAbbrev reasoning steps -- i.e., ranking, mutation, synthesis, and testing -- for the design search.
Its discovery dynamics for the \textit{Hybrid Human-AI design} scenario -- as depicted in Figure \ref{fig-results-KDM} A-B -- is instantiated as 
\begin{align}
    \underline{x}_{D_i}(k_i+1) &= f_{AI}\left(\underline{x}_{D_i}(k_i), p_i(k_i), \underline{x}_H(k_i)\right) \\
    &= \begin{cases} 
        \underline{x}_{D_i}(k_i) \sim P(\underline{x}_{D_i}|\underline{x}_H(m), E_H), 
        & \text{if } k_i = 0 \\[0.5em]
        \underline{x}_{D_i}(k_i) + \lambda \nabla f_E(\underline{x}_{D_i}(k_i)), 
        & \text{if } 
        \left\| \nabla f_E(\underline{x}_{D_i}(k_i)) \right\| > \epsilon_l \quad \text{and} \quad k_i < k_{i}^{\max}
        \\[0.5em]
        \underline{x}_{D_i}(k_i^{\text{last}}), 
        & \text{otherwise}
    \end{cases}\\
    p_i(k_i) &= f_E( \underline{x}_{D_i}(k_i) ), \\
    I^*(m) &= \arg\max_i p_i(k_i^{\text{last}}).
\end{align} 
At the start of each trial $m$, the human defines the initial search conditions and parameters, including the sampling distribution $P(\cdot)$ and the mean sampling radius $r_a$. Each AI design assistant $i$ then performs an independent local search in the cost function landscape $f_E(x)$, tracked by the iteration index $k_i$. 
The search begins with $k_i = 0$, where the assistant’s start position $\underline{x}_{D_i}(0)$ is drawn from $P(\cdot)$, conditioned on the human’s current design state $\underline{x}_H(m)$ and experience level $E_H$. For subsequent iterations, the assistant updates its design candidate using a gradient-based approach with learning rate $\lambda$, provided the gradient magnitude exceeds the threshold $\epsilon_l$ and $k_i \leq k_i^{\max}$. If neither condition is met, the assistant terminates its search and returns the last evaluated design at step $k_i^{\text{last}}$. The variable $\underline{x}_{D_i}(k_i)$ denotes the current design candidate of assistant $i$, and $p_i(k_i) = f_E(x_{D_i}(k_i))$ is its corresponding evaluated fitness.
After each trial, the best of all assistants' final results $p_i(k_i^\text{last})$ becomes $I^*$, representing the index of the assistant achieving the highest fitness in that trial.

The human expert dynamics is
\begin{align}
    \underline{x}_H(m) &= [\underline{x}_h(m), r_a(m)]^\top, \\
    \underline{x}_h(m+1) &= 
    \begin{cases}
        \underline{x}_D^*(k_{I^*}^\text{last}), & \text{if }
        f_E\left(\underline{x}_D^*\left(k_{I^*}
        ^{\text{last}}\right)\right) > f_E\left(\underline{x}_h(m)\right)
        \quad
        \text{and}
        \quad 
        \left|f_E(\underline{x}_h(m)) - p_d\right| \geq \epsilon_H\\
        \underline{x}_h(m), & \text{otherwise}
    \end{cases} \\
    r_a(m+1) &= 
    \begin{cases}
        r_a(m) + \Delta r, & \text{if } 
        f_E(\underline{x}_D^*(k_{I^*}^{\text{last}})) \leq f_E(x_h(m))\\
        r_a(m), & \text{otherwise},
    \end{cases}
\end{align}
where the human state $\underline{x}_H(m)$ is defined as a two-dimensional vector comprising the human current best-known design $\underline{x}_h(m)$ and the mean sampling radius $r_a(m)$. 
If the assistants' result $\underline{x}_D^*(k_{I^*}^{\text{last}})$ outperforms the human’s current best design and the target fitness $p_d$ has not yet been reached within the tolerance $\epsilon_H$, the best design component of the human state, $\underline{x}_h(m+1)$, is updated to this new design. Otherwise, $\underline{x}_h(m+1)$ remains unchanged. 
The second component of the human state, $r_a(m)$, is updated to adjust the assistant starting position sampling: If no better maximum is found in the current trial, $r_a$ is increased by $\Delta r$ to promote a broader search in the following trial. It remains constant if an improvement is found. These updates to $\underline{x}_H(m)$ jointly determine the search configuration for the next trial. The process repeats until the target design quality is achieved within the specified tolerance.

The overall design time of the \emph{Hybrid Human-AI} process is expressed as
\begin{align}
    T_D &= \sum_{m=1}^{N_{m}} \max_i \left( N_{m,i} \cdot \frac{\Delta t}{s} \right).
\end{align}
Here, $T_D$ is the total search time, $m$ indexes the human-guided trials, and $N_m$ is the total number of such trials. $N_{m,i}$ denotes the number of iterations performed by assistant $i$ within trial $m$, and $\Delta t$ is the baseline iteration step time. 
The scaling factor $s$ models the execution speed of the AI design assistants relative to the human designer.
For our generated results, we conservatively assumed $s = 10$ and all assistants to operate in parallel during each trial.

The \textbf{Human-only} design scenario is the baseline setup and uses the same components and functional principles as the hybrid model to conduct the design search. However, it lacks any form of search parallelization. 
Analogously to the hybrid model, the human uses local search runs to find the surrounding local optimum, modeled through a gradient-based approach. However, instead of using multiple parallelized AI design assistants, each local search run is conducted in series by the human. A single search trial from a human perspective is finished if the designated number of search runs per trial is reached.
The local search run execution, including start position sampling, search execution, result analysis, and parameter update, is chosen identically to the hybrid model.

\subparagraph{Design and Synthesis Time}
As outlined in the Results section, the \DesignDiscoveryModel further quantifies how the number of trials, evaluation resources, and evaluation times per iteration affect the achievable design optimization time:
\begin{align}
    T_{\text{opt}} &:= N_{m} \left[ T_{\text{H}} + T_{\text{APE}} \right] \\
    T_{\text{APE}} &:=
    \underbrace{ \left\lceil \max\left( \frac{N_{\text{sim}}}{N_{\text{cores}}}, 1 \right) \right\rceil T_{\text{si}} }_{T_{\text{sim}}} + 
    \underbrace{ \left\lceil \max\left( \frac{N_{\text{exp}}}{N_{\text{cells}}}, 1 \right) \right\rceil T_{\text{ei}} }_{T_{\text{exp}}},
\end{align}

where, $T_{\text{opt}}$, $N_{m}$, and $T_{\text{H}}$ denote the total optimization time, the number of human-guided design trials, and the human process time per trial;  $T_{\text{sim}}$, and $T_{\text{exp}}$ the total time for simulation- and experiment-based evaluations; $N_{\text{sim}}$ and $N_{\text{exp}}$ the numbers of required simulation and experimental evaluations per trial; $N_{\text{cores}}$ and $N_{\text{cells}}$ the available simulation cores and experimental evaluation units; and $T_{\text{si}}$ and $T_{\text{ei}}$ the evaluation time per iteration for simulation and experiment, respectively.

Finally, the number of required trials and iterations is either fixed or defined as a function of the number of design parameters $N_D$, as:
\begin{align}
    N_{m} = N_{\text{exp}} = N_{\text{sim}} := N_{D}^3.
    \label{eq-scaling: iter-nums_case-2}
\end{align}

Detailed results and an extended formalization of this design and synthesis time analysis are provided in the Supplementary Material. These cover the underlying assumptions, design time, and parameter scaling relations, as well as the corresponding design-time scaling graphs for the three evaluation scenarios—experiment-only, increasing design complexity, and simulation-based evaluation.

\paragraph{\TestbedAbbrev}

\TestbedAbbrev is a domain-specific \emph{self-driving engineering laboratory} that implements \textit{Exogenous} \DesignPrincipleName (\DesignPrincipleAbbrev) as its task-grounded operational principle, enabling the rapid, data-driven evolution of task-specific hardware for manipulation scenarios that are difficult to simulate accurately (see Fig. \ref{fig-testbed-process}).

The fingertip design optimization is based on this physically grounded evolutionary optimization strategy. 
Its objective is to discover designs that reach the desired task performance $p_d$, such as 3 mm button displacement or firm string and fabric pulls of 50 and 52 N, respectively.
The optimization process contains three essential steps: Fingertip design, prototyping, and physical evaluation.

The automatic synthesis and evaluation process of this optimization builds on our prior work on gripper finger production and testing for small-batch manufacturing \cite{Ringwald2023_TaskSpecificModularGripper}. 
These efforts provided initial insights into the experiment-based evaluation aspects of \DesignParadigmAbbrev -- such as rapid gripper finger prototyping, exchange, and application -- as well as into the fingertip design representations \cite{Ringwald2023_AutomaticGripperFingerDesign}, being advanced and integrated into the \TestbedAbbrev infrastructure.

The system operates as follows. The human expert designer defines an initial fingertip base geometry, potentially tailored to the specific manipulation scenario to ensure mechanical compatibility with the gripper finger and technical feasibility for automated fabrication. 
The base geometry is expressed as a parametrized point collection, from which a subset of task-relevant parameters -- such as tip height or width -- is selected by the human designer for physical evolution. 
With the help of the expert designer guidance, this targeted parameter selection reduces the otherwise high-dimensional search space to regions of interest with a higher likelihood of achieving functional designs, while reducing the number of optimization variables and preserving the ability to explore fitness-critical features.
For each canonical experiment scenario (push-button, pull-string, pull-fabric~1 and~2), a corresponding design template is defined, all sharing this common parametrized fingertip representation. Each instantiated fingertip design is thus fully described by a specific assignment of the underlying design parameters, which determine the resulting fingertip geometry.
As soon as these parameters are assigned values by the optimization routine, the fingertip design point collection is converted into STL and G-Code files \cite{LoC_STL_2025, latif2021review,thomas2000nist} and transferred to the automatic fingertip production and evaluation testbed infrastructure (Fig. \ref{fig-testbed-process} B-1).
The optimization routine, as well as the fingertip design process, was implemented and executed using Mathworks Matlab.

The \TestbedAbbrev testbed implements the two main operators \emph{design synthesis}, and \emph{design testing} (see Fig. \ref{fig-testbed-process}) of the \DesignParadigmAbbrev paradigm and the underlying \DesignPrincipleAbbrev cycle for the gripper fingertip optimization.
Figure \ref{fig-testbed-process} A depicts the cycle of these generalized design, synthesis, and testing operations across seven steps.
After the fingertip design (step 1), the \textit{Design synthesis} implements fingerbase provision (step 2), fingertip production (step 3), finger storage (step 4), and finger disposal (step 7). 
\textit{Design testing} covers the operator's finger end-effector assembly/disassembly (step 5) and finger testing (step 6).
Accordingly, to realize a single iteration cycle, a fingerbase is transferred from a storage to a production unit, building the fingertip on top of the fingerbase. The resulting finger is then assembled to an end-effector and tested. After testing, the finger is removed from the system to enable the next iteration.

The fingerbase provision is realized via a box magazine.
Fingertip production is implemented via FDM (Fused Deposition Modeling) 3D-printing.
Finger storage operation is realized via a custom active storage system.
Finger end-effector assembly is executed via a custom gripper \QFEName (\QFEAbbrev), while design testing is conducted via a modular task board. 
The task board concept provides a modular, scalable benchmarking device that standardizes the evaluation of robotic skills across sites, enabling reproducible testing, remote fitness comparison, and even distributed competitions as demonstrated in the Robothon Grand Challenge \cite{so2022taskboard_remote_competitions}. 
A custom version of this task board concept was implemented, enabling the flexible and standardized testing of desired design functionality -- the canonical deformable object manipulation scenarios.
This test platform provides \textit{exogenous} real-world process feedback that directly drives the \textit{Exogenous} \DesignPrincipleAbbrev process.
The operations \textit{finger transfer}, \textit{finger end-effector assembly}, \textit{finger disposal}, and \textit{testing} are executed by two tactile robot systems, denoted the \ProtoBot -- responsible for synthesis-related tasks -- mainly executing pick and place operations in cooperation with the supporting synthesis infrastructure (3D printers, fingerbase storage, finger magazines) --, and the \GuineaBot -- equipped with the \QFEName to autonomously conduct the fingertip evaluation tasks and testing $p \stackrel{?}{=} p_d$.

The \ProtoBot autonomously picks fingerbases from the corresponding fingerbase magazine and inserts them into custom finger-holders which fixate their position during printing (Fig. \ref{fig-testbed-process} B-2).
The fingertip STL-files are automatically sliced with PrusaSlicer through its command-line interface, programmatically invoked by the testbed firmware. The resulting G-Code is post-processed to prevent printer-head collisions and transferred to the 3D printers through an OctoPrint server via the OctoRest API over the local Ethernet network, enabling the printers to autonomously execute parallel synthesis of the current \DesignPrincipleAbbrev population.
After finishing the printing process, the \ProtoBot extracts the finger from the finger-holder of both printers and inserts it into a finger magazine (Fig. \ref{fig-testbed-process} B-4).
This finger magazine enables the \GuineaBot to autonomously load and test the processed fingers -- using the custom \QFEName mounted to the \GuineaBot's gripper (Fig. \ref{fig-testbed-process} B-5).

The finger fitness testing is conducted on a designated task board test station, with a design depending on the corresponding experiment scenario (Fig. \ref{fig-testbed-process} B-6).
The \emph{push-button} setup comprises a handle and a countersunk spring-loaded button body. An integrated hall-effect sensor detects the button displacement via a magnet inside the button body. By grasping the handle, the push-button fingertip spike displaces the button, which gets sensed by the sensor and fed back to the optimization routine.
The \emph{pull-string} setup contained simple spool structures that tension a polymer tendon. The evaluation was conducted by grasping and pulling the string multiple times with step-wise increasing force (15-50 N in 14 steps). As soon as the string slipped through the gripper fingertips, the test was stopped, and the latest successful pull force value was used to indicate the design iteration fitness.
The \emph{first pull-fabric} setup used two vertically aligned rolls to tension a wrapped fabric. Similar to the pull-string scenario, the evaluation was conducted by grasping and pulling the fabric multiple times with step-wise increasing desired pulling force (16-44 N in 15 steps). After each test, the fabric roll screws got manually loosened to roll up the used fabric and position a fresh fabric area for the next test. This process was necessary since the repetitive grasp attempts and scratching operations changed the material properties of the tightly woven fabric area after the test.
The \emph{second pull-fabric} setup uses a single wide horizontal cylinder to roll up the width of the towel fabric. The width was fabricated by cutting and sewing multiple towels of the same type and brand together. The wider setup enables the \GuineaBot to change the horizontal grasp position after each grasp and pull step to always use a new fabric area for each pull step (25-52 N in 10 steps). After each test run, the used fabric width is manually cut off, and a new width is rolled up by loosening the horizontal roll jamming screw. This process further minimizes the influence of changing material properties during the test process.

The selected manipulation scenarios for the fingertip design optimization are canonical as they embody three representative classes of physical interaction present in a large range of manipulation skills and applications. 

\textit{Compliant mechanism point-contact manipulation} of the push-button task involves the precise, constrained displacement of a compliant or deformable mechanism via a localized contact. This class is important for actuating mechanical interfaces such as buttons, switches, and triggers, and extends to tool operation, machinery control, and any interaction requiring accurate force application over a limited range of motion. 

\textit{Tensile flexible manipulation} of the pull-string task entails generating and controlling tensile loads in slender, flexible bodies, a skill highly relevant to cable routing, knot tying, lacing, and handling elongated deformable materials in assembly or textile processes. 

\textit{Compliant surface manipulation} of the pull-fabric task focuses on establishing and maintaining stable, high-friction contact with deformable surfaces, advancing reliable grasping, folding, tensioning, and shaping of soft goods such as fabrics, foils, or biological tissues.
These interaction classes -- and the fingertip designs optimized for them -- are challenging to model in simulation due to their complex, nonlinear, and often difficult-to-predict behavior of compliant and deformable (natural) materials under contact. Accurately capturing these behaviors would require modeling large, unknown deformations, frictional surface interactions, and material-specific properties, all of which are highly sensitive to small variations in geometry and environmental conditions.
A characterization of such interaction dynamics for a model identification would require measuring core physical characteristics such as the tactile contact and tangential (shear) force distribution across the fingertip surface, the local contact surface deformation, and the vibrational signatures arising during sliding interactions. In addition, capturing the global object pose and deformation state would provide critical data for a corresponding interaction model.

After completing the corresponding scenario test, the evaluation feedback is routed directly to the evolutionary optimization routine.
The testbed is able to produce two fingertips partially in parallel, but in its current form, it still executes the fitness testing in series due to laboratory limitations. 
 
The testbed operators have been implemented using active mechatronic modules instead of the passive mechanical elements in \cite{Ringwald2023_TaskSpecificModularGripper}, in order to improve flexibility and operational reliability.
Finger-holder, finger magazine, \QFEAbbrev system, and test station use a designated Raspberry Pi with motor drivers and the corresponding firmware to operate and interface the actuators and sensors of the mechatronics modules to the Python-based testbed routine and optimization software. The communication between Raspberry Pi boards and the testbed computer was conducted via the TCP/IP protocol. 

An overview of the \TestbedAbbrev components, mechatronics architecture and communication interfaces, the optimization approach specifications, task scenarios, the experiment result data, as well as videos of the optimization process and experimental evaluations are provided in the Supplementary Material.

\subparagraph{Synthesis Quality Evaluation}
To evaluate the impact of production-related geometry errors during the optimization process, we conducted a systematic geometry error analysis based on high-resolution 3D scanning of fabricated fingertip samples. 
A continuous sequence of fingertip samples produced during the optimization runs was selected for analysis to capture potential error evolution across the iterative design process. 
To quantify these geometry deviations, each sample was scanned and compared to its virtual design reference by taking standardized geometry deviation measurements (see Fig. \ref{fig-main} P). 
For this, the cross-section geometry of the fingertip was segmented into three primary body areas: The top region(s), the side flank bodies, and the base plate. Within these regions, several feature categories were defined to capture relevant geometric deviations. For the top region, deviations included minimum and maximum height differences as well as edge deviations along the top perimeter. Additional features across all applicable regions included area differences compared to the reference design and the presence of local artifacts, which were characterized by their number, height, and radius.

Multiple instances of similar geometry zones (e.g., side flanks) were further evaluated using minimum, maximum, and mean deviations across these repeated measurements, resulting in a high-dimensional feature vector with N distinct features per sample (see Fig. \ref{fig-main} Q).
To analyze the production consistency, we examined the spread of the mean feature values across all scanned samples. The resulting feature footprint (Fig. \ref{fig-main} R) suggests a uniform distribution of mean geometry errors throughout the optimization run. This indicates that observed variations in fingertip fitness are not systematically correlated with manufacturing inaccuracies. 
Accordingly, the convergence behavior and task-specific success of the fingertip designs support the conclusion that the observed optimization outcomes were not governed by production geometry errors.

A detailed description of the synthesis quality evaluation process, including scan setup and pipeline, feature extraction, scan measurement, and error footprint results, can be found in the supplementary material.

\subparagraph{Fingertip Optimization Experiments}
The results, summarized in Figure \ref{fig-results-experiments} A-D, illustrate the progression of task error as a function of both the number of design iterations and the design parameters.
The task error \(e \in [0,1]\) is defined by linearly mapping the measured physical quantity to the unit interval based on its minimum and maximum physical values, such that the best outcome corresponds to \(e=0\) and the worst outcome to \(e=1\).
The task error represents an inverse measure of the task fitness:
\begin{equation}
    e \;=\; 1 - p.
\end{equation}
For the push-button manipulation scenario, the error is defined as
\begin{equation}
    e_{\text{button}} \;=\; 1 - \frac{\hat{x} - x_{\min}}{x_{\max} - x_{\min}},
\end{equation}
where \(\hat{x}\) denotes the measured button displacement, and \(x_{\min},x_{\max}\) specify the physical travel limits of the button.  
For the pull-string and pull-fabric scenarios, the error is defined as
\begin{equation}
    e_{\text{pull-}X} \;=\; 1 - \frac{\hat{F}^{\star} - F_{\mathrm{start}}}{F_{\mathrm{max}} - F_{\mathrm{start}}},
\end{equation}
where \(\hat{F}^{\star}\) is the measured last-successful pulling force, and \(F_{\mathrm{start}},F_{\mathrm{max}}\) indicate the lower and upper bounds of the tested force range, respectively. 

A detailed description of the fingertip optimization results, including the experimental evaluation videos for all optimization iterations, can be found in the supplementary materials.

\subparagraph{Validation}
After the fingertip design optimization for the pull-fabric scenarios, we conducted a consecutive validation of the best and worst fingertip.

These validation experiments have been conducted with a bimanual humanoid upper body, comprising two impedance-controlled 7-DoF robots, equipped with their standard parallel finger gripper \cite{schneider2024scalable_platform_robot_learning}. The robots are operated via a custom robot planning and control framework \cite{johannsmeier2019framework}, utilizing Cartesian impedance control and a pose-to-pose $C^2-$interpolation-based trajectory planner for reproducible skill performance testing.
The design characteristics of the selected fingertip iterations were transferred via an adapted fingertip design to the two-arm setup to enable mounting to the parallel gripper fingers.

The validation tests are conducted by first moving the robot's end-effector into a neutral reference position, placing the fabric sample on the lower gripper fingertips, closing one gripper after the other, and conducting a subsequent horizontal pulling motion (see Fig. \ref{fig-main} M).
The pulling task was implemented as a Cartesian offset motion with a maximum external force threshold of 52 N, identical to the optimization experiments. As soon as 52 N has been reached, the pull motion was stopped. Otherwise, a defined pull distance of 25 cm per arm was executed.

Different test areas have been marked on each fabric sample to always use a new, unaffected textile zone for each individual validation test.
A detailed description of the bimanual validation setup and task, together with the corresponding pictures and videos, can be found in the Supplementary Material.

\clearpage %

\section*{Acknowledgments}
We thank Samuel Schneider, Lingyun Chen and Lars Johannsmeier for their guidance on the testbed robot setup, operation, and programming;
Edmundo Pozo Fortunic for his guiding support to the testbed electronics implementation, operation, and firmware development;
Christian Faatz, and Rolando Franjga, Dennis Knobbe, Robin Kirschner, Julian Kiesgen for their valuable discussions regarding the testbed hardware components;
Peter So, for the task board setup and operation support. 
Valentin Le Mesle, Shuang Li, and Florian Voigt for their input and feedback regarding the optimization scenario selection;
Mehmet Can Yildirim for his guidance on the 3D scanning analysis and his feedback regarding the testbed hardware component development;
as well as Abdalla Swikir for his fruitful discussions and feedback throughout the development of this approach.
\paragraph*{Funding:}
We gratefully acknowledge the funding of this work by the Alfried Krupp von Bohlen and Halbach Foundation, as well as the Deutsche Forschungsgemeinschaft through the Gottfried Wilhelm Leibniz Programme (award to Sami Haddadin; grant no. HA7372/3-1).
The authors further acknowledge the funding of the German Research Foundation (DFG, Deutsche Forschungsgemeinschaft) as
part of Germany’s Excellence Strategy – EXC 2050/1 – Project ID 390696704 – Cluster of Excellence “Centre for Tactile Internet with Human-in-the-Loop” (CeTI) at Technische Universität Dresden, and the Lighthouse Initiative KI.FABRIK Bayern by StMWi Bayern (KI.FABRIK Bayern Phase 1: Aufbau Infrastruktur and KI.Fabrik Bayern Forschungs- und Entwicklungsprojekt, grant no. DIK0249).
\paragraph*{Author contributions:}
S.H. and J.R. developed the overall methodological framework, optimization and validation scenario, and testbed setup selection, the result analysis, as well as the \DesignDiscoveryModel theory development. J.R. implemented the \DesignDiscoveryModel, developed the experiment hardware and software, and conducted the optimization and validation experiments as well as the scanning analysis. 
The manuscript was written by S.H. and J.R.
The results are presented in the interpretation of S.H. and J.R. All authors read the manuscript.
\paragraph*{Competing interests:}
S.H. was a shareholder of Franka Emika GmbH, the manufacturer of two used robot manipulators. All other authors declare no competing interests.
\paragraph*{Data and materials availability:}
The supplementary material supporting this study is available via:
\url{https://syncandshare.lrz.de/getlink/fiYC3joGTgrMJ4t2BEfEZY/}. \\
The repository contains the Supplementary Material PDF, accompanying videos, source code, experimental datasets, and the analysis and visualization scripts required to reproduce the reported simulations, optimization, and validation results, as well as the synthesis-quality analyses.

\end{document}